\documentclass[letterpaper]{article} %
\usepackage{aaai2027}  %
\usepackage[hyphens]{url}  %
\usepackage{graphicx} %
\usepackage{natbib}  %
\usepackage{caption} %
\usepackage{algorithm}
\usepackage{algorithmic}
\usepackage{booktabs}
\usepackage{amsmath,amssymb} %
\newcommand{\method}{CARE-OPD}
\newcommand{\muref}{\mu_{\mathrm{ref}}}
\newcommand{\muteacher}{\mu_{m}}

\title{\method: Calibrated Reward Extrapolation for\\ Multi-Teacher On-Policy Distillation of Flow-Matching Models}

\author{
    Tiankuo Hou,
    Zhong Fan,
    Ronghui Mu\corresponding,
    Xiaoyang Wang\corresponding
}
\affiliations{
    University of Exeter\\
    Exeter, United Kingdom\\
    \{th615, z.fan, r.mu2, x.wang7\}@exeter.ac.uk
}

\begin{document}

\maketitle
\makeatletter
\insert\aaai@thanksins{\noindent\footnotesize This is an extended version of the paper accepted at AAAI-27, including appendices not in the proceedings version.}%
\makeatother

\begin{abstract}

On-Policy Distillation (OPD) sidesteps the conflicting gradients of joint multi-reward optimization by replacing it with distillation from several reward-specialized teachers. The resolution, however, is bought with a hard capability ceiling: \textbf{the student can only inherit what its teachers already achieve}. Consequently, the next leap forward in OPD will not come from tighter imitation, but from distillation schemes that let the student move beyond the teachers. To this end, we propose CAlibrated Reward Extrapolation OPD (CARE-OPD), which lifts this ceiling by training the composed student toward a \emph{per-teacher} extrapolation rather than the teacher itself. For the training loss, we show that the candidate OPD objectives differ only in how they weight the velocity residual at each step of the flow trajectory. Based on the analysis of this weighting family, we formulate the loss function for multi-reward OPD. Finally, we supervise the student at a single, \emph{uniformly drawn} query point per rollout. This yields an unbiased estimate of the average per-step gradient under dense supervision.
In experiments on SD3.5-M with three reward teacher models, CARE-OPD surpasses the teacher models on both structured tasks without sacrificing preference alignment and outperforms all OPD baselines, setting a new \textbf{state-of-the-art} for multi-reward on-policy distillation. With single-point supervision, stopping at the query step increases update throughput by $1.45\times$ over full rollouts while maintaining quality comparable to dense supervision.

\end{abstract}

\begin{links}
    \link{Code}{https://github.com/tankuccino/CARE-OPD}
\end{links}

\section{Introduction}

\begin{figure}[t]
\centering
\includegraphics[width=0.45\columnwidth]{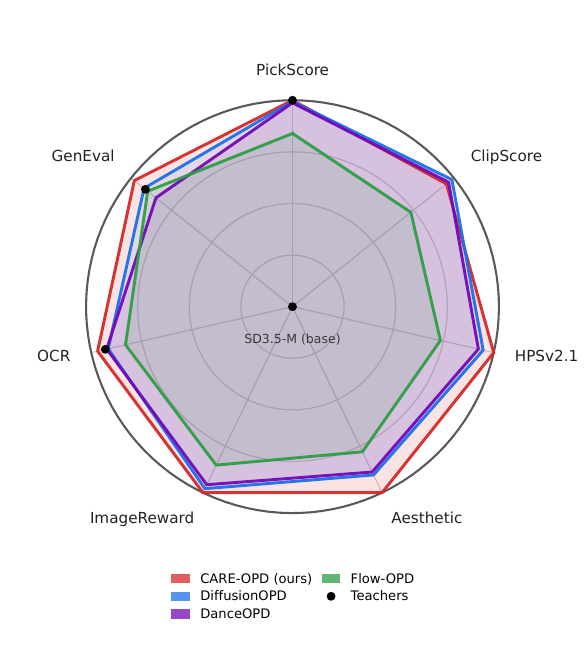}\hfill
\includegraphics[width=0.50\columnwidth]{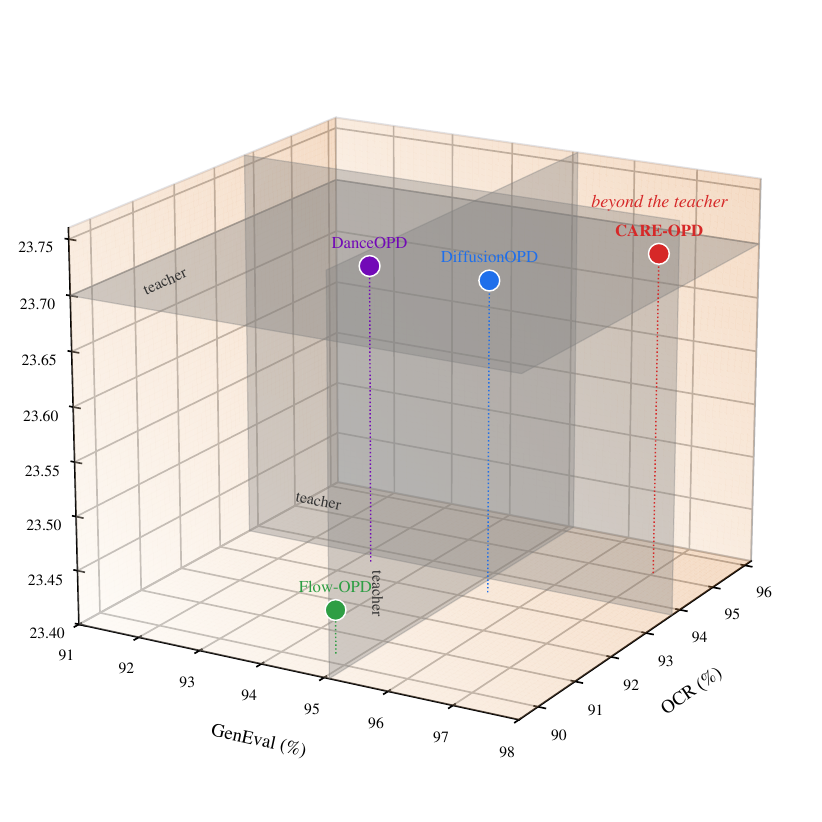}
\caption{Performance at the checkpoints in Table~\ref{tab:main}.
\textbf{Left.} The seven radar axes are normalized relative to SD3.5-M
and power-scaled ($\gamma=1.2$) for visual clarity. Black dots mark
the teachers on their respective tasks.
\textbf{Right.} PickScore, OCR, and GenEval in their original units.
Gray planes mark teacher scores. The dense \method{} student surpasses
both structured-task teachers and matches the preference teacher.}
\label{fig:radar}
\end{figure}

Text-to-image flow models can be trained to align with the qualities human users actually care
about (visual appeal, legible text, faithful object layout) by reinforcement
learning with reward models. Although the machinery for optimizing a
single reward is now mature, users want these qualities together, and joint
multi-reward RL entangles two distinct jobs in one shared parameter set:
\emph{exploring} how each individual reward is earned, and \emph{integrating}
the resulting capabilities into one model. The entanglement is what hurts:
gradients from different rewards conflict, and gains on one reward come at
the expense of another. On-policy distillation (OPD) decouples the two jobs.
Exploration is assigned to the teachers: each teacher receives its own reward and is trained to be a specialist with single-task RL, where there is no gradient conflict.
Integration then reduces to supervised learning: the teachers are queried on
the student's own rollouts, and the student is trained to match the teachers'
outputs.

However, this recipe has a \emph{ceiling} \citep{jiang2025distribution,yin2024one,zhou2024adversarial}. The distillation target is the
teacher, so the objective is minimized when the student reproduces
each teacher at every point along the student's own sampling trajectory, and
each teacher is bounded by its own RL training recipe, i.e., the reward
it optimized, its KL anchor, and how long it was trained. Under composition,
where the targets conflict on shared states, the student typically lands
\emph{below} this inherited bound.

``Tristo \`e quel discepolo che non avanza il suo maestro'' --- wretched is the student who does not surpass their teacher. Leonardo da Vinci's complaint is the
condition every OPD student is trained into, and it raises the research
question we ask here: can a student be trained \emph{beyond} the teachers it
distills from? Our approach is inspired by what reward alignment leaves
behind. The difference between the teacher's predictions and those of the frozen
reference model reflects the effect of reward alignment. This difference suggests
a \emph{direction} for extrapolation beyond the teacher.
Prior work shows such directions stay informative past their endpoints, in
function space \citep{ho2022classifier} as well as in weight space
\citep{zheng2025model}, and for LLMs \citet{yang2026learning} have already
turned one into a distillation target, upweighting the teacher's implicit
reward over discrete tokens. We hypothesize that the same holds for the teacher--reference difference in flow matching, where the
extrapolated distribution admits an exact closed form.
Moreover, different teachers may benefit from different extrapolation budgets.
Motivated by this, we propose \emph{CAlibrated Reward Extrapolation OPD}
(\method{}), which replaces ``match the teacher'' with a target
placed beyond it, by one budget per teacher set by a short trained sweep;
dialing every budget back to one recovers plain OPD as a special case.

The new target leaves the form of the loss open. We use the plain MSE between
the student's per-step mean and the extrapolated target, and show that other possible forms of loss (mean vs.\ velocity matching, MSE vs.\ KL) are all
re-weightings of one shared velocity residual.
Training with each of the four objectives shows that mean-matching MSE
(which implicitly emphasizes low-noise steps)
performs best in the multi-teacher setting.

Extrapolation also introduces additional computational overhead, as both the teacher and the reference model must be queried at every supervised step.
To reduce this overhead, we introduce single-point supervision, which uniformly samples one query state per trajectory.
Since the time-dependent weighting is already incorporated into the loss, no additional weighting is needed in the sampling distribution.
Uniform sampling therefore yields an unbiased estimator of the average per-step gradient under dense supervision.
Furthermore, the rollout can terminate at the sampled query state, as subsequent states do not contribute to the loss.
This further reduces training cost.

On SD3.5-M with three reward teachers, the calibrated student surpasses its
teachers on both structured tasks at no preference cost, and outperforms
every OPD baseline (Fig.~\ref{fig:radar}). The single-point variant
reaches comparable quality. Stopping at the query step increases its update
throughput by $1.45\times$ over full rollouts.

Our contributions are:
\begin{itemize}
\item \textbf{Calibrated reward extrapolation}, which replaces the teacher as
the distillation target with a closed-form target beyond it, one calibrated
extrapolation budget per teacher, letting the composed student surpass its teachers.
\item \textbf{The loss form for multi-teacher OPD}, selected by training all
candidate objectives, each a re-weighting of one shared velocity residual;
empirically, the choice matters only under multi-teacher composition.
\item \textbf{Single-point supervision}, which provides an \emph{unbiased}
estimate of the average per-step gradient with one query per rollout and
matches the quality--time trajectory of dense supervision at a fraction
of the per-update cost.
\item \textbf{State-of-the-art results for multi-reward OPD}: evaluated on
SD3.5-M with three reward teachers, \method{} surpasses its teachers on both
structured tasks at no preference cost and outperforms every OPD baseline.
\end{itemize}

\section{Related Work}

Reinforcement learning aligns diffusion and flow models to a \emph{single}
reward well, whether by policy gradients over the denoising chain
\cite{black2024training,fan2023dpok,NEURIPS2025_3a10c465,xue2025dancegrpo},
backpropagation through differentiable rewards
\cite{clark2024directly,prabhudesai2023aligning,xu2023imagereward}, or offline
preference optimization \cite{wallace2024diffusion,dong2023raft}; our teachers
are its products. Composing several rewards in one run remains hard: even with
the rewards scalarized into a single advantage \citep{diffusionnft}, the
conflicting gradients couple through shared parameters. On-policy distillation
decouples the problem, and its members differ in how they supervise the
student's rollouts. DiffusionOPD \cite{li2026diffusionopd} matches the
teacher's per-step means \emph{densely}, at every step of every rollout.
DanceOPD \cite{zhou2026danceopd} instead supervises a single query state
per rollout, but draws it from a Beta prior biased toward low noise and
regresses an unweighted velocity MSE, where we draw uniformly under the
schedule-induced mean weighting. Flow-OPD \cite{fang2026flow} retains
policy-gradient machinery, with a per-step KL to the teacher as the reward.
In all three the target \emph{is} the teacher, so reproducing it is the
optimum and the teachers bound the student.

\emph{Extrapolation} lifts a model past its given capability without further
training: classifier-free guidance between unconditional and conditional fields
\cite{ho2022classifier}, ExPO scaling an aligned weight delta by a dev-set
coefficient \cite{zheng2025model}, task arithmetic composing such deltas across
skills \cite{ilharco2022editing}. For LLMs, Yang et al.\ upweight a teacher's
implicit log-probability reward to place the distillation target beyond that
teacher \cite{yang2026learning}. AlignDistil instead constructs token-adaptive
distillation targets by extrapolating between standard and reverse DPO logits
\cite{zhang2025aligndistil}. Yang et al.'s sequence-level target has an
intractable normalizer and is optimized with a policy gradient, while
AlignDistil constructs a token-level distribution for KL distillation. In
multi-teacher flow matching, equal-variance Gaussian transitions give the
extrapolated target an exact, closed-form mean. We regress the student's step
mean onto this target and calibrate a separate extrapolation budget for each
teacher. Appendix~\ref{app:related} surveys these lines in full.

\section{Preliminaries}

\subsection{Flow Matching and Notation}
\label{sec:fm}
A flow-matching generator \citep{flowmatching,reflow} defines a noising path
$z_\sigma=(1-\sigma)x_0+\sigma\varepsilon$ between data $x_0$ and Gaussian noise
$\varepsilon$, and trains a velocity field $v_\theta(z,\sigma,c)$ to regress
$\varepsilon-x_0$ under text condition $c$. Sampling integrates the
probability-flow ODE from noise ($\sigma=1$) to data ($\sigma=0$) on a discrete
grid $1=\sigma_0>\sigma_1>\dots>\sigma_T\approx 0$ by iterating the per-step
\emph{denoising mean}
$\mu_\theta(z_j):=z_j-\Delta\sigma_j\,v_\theta(z_j,\sigma_j,c)$ with
$\Delta\sigma_j:=\sigma_j-\sigma_{j+1}$, i.e., $z_{j+1}=\mu_\theta(z_j)$.
Throughout, the base model has frozen weights $\theta_0$, each teacher $m$ is a
task-specific LoRA adapter $\Delta\theta_m$ on the same backbone, and the student is a
separate LoRA trained from zero initialization; we train with $T{=}10$ steps under
the SD3.5 shifted schedule and evaluate with the benchmark sampler ($40$ steps),
the ``train coarse, infer fine'' recipe established in prior work
\citep{NEURIPS2025_3a10c465,zhou2026danceopd}.

\subsection{Multi-Teacher On-Policy Distillation}
DiffusionOPD \citep{li2026diffusionopd} distills $M$ single-task teachers into
a shared student. Its key feature is that teachers provide supervision at states
visited by the student. At each iteration, the method selects a teacher $m$ in
round-robin order, samples a prompt from that teacher's task distribution, and
generates a student trajectory $z=\{z_j\}_{j=0}^{T}\sim\pi_\theta$. The rollout
is treated as fixed during the subsequent update, that is, gradients do not
propagate through the sampled states.

The student is trained to match the selected teacher's denoising mean at each
supervised step,
\begin{equation}
\mathcal{L}_{\mathrm{OPD}}
=\mathbb{E}_{m,\,z\sim\pi_\theta}\;
\sum_{j=0}^{K-1}\tfrac{1}{2}
\bigl\lVert \mu_\theta(z_j)-\mu_m(z_j)\bigr\rVert^2 ,
\label{eq:opd}
\end{equation}
where $\mu_m$ is the denoising mean of teacher $m$, $K=\lfloor\kappa T\rfloor$,
and $\kappa=0.99$ excludes the final near-zero-noise step.
For Gaussian transitions with shared isotropic covariance, the per-step
reverse KL reduces to an inverse-variance-weighted squared error between
their means. Eq.~\eqref{eq:opd} omits this weighting. We examine
KL-inspired weighting schemes in Sec.~\ref{sec:muv}.
Substituting the Euler update (Sec.~\ref{sec:fm}) into Eq.~\eqref{eq:opd}
yields an equivalent step-weighted velocity regression objective,
\begin{equation}
\mathcal{L}_{\mathrm{OPD}}
=\mathbb{E}_{m,\,z\sim\pi_\theta}\;
\sum_{j=0}^{K-1}\frac{\Delta\sigma_j^{2}}{2}
\bigl\lVert v_\theta(z_j)-v_m(z_j)\bigr\rVert^2 .
\label{eq:weight-identity}
\end{equation}
Here, $v_m$ denotes the velocity field of teacher $m$.
Writing
$\delta_j=v_\theta(z_j)-v_m(z_j)$, each objective we compare in
Sec.~\ref{sec:muv} reduces, up to a common constant, to the per-step term
$\mathcal{L}_j=w_j\lVert\delta_j\rVert^{2}$ and differs only in the weight
$w_j$. Eq.~\eqref{eq:opd} corresponds to $w_j=\Delta\sigma_j^{2}$.

\section{Method: \method}
\method{} builds on Eq.~\eqref{eq:opd} through three design choices:
the distillation target, the loss weighting, and the supervision
frequency. First, the original objective encourages the student
to match the teacher, with no explicit incentive to improve beyond
it. Sec.~\ref{sec:care} introduces a calibrated target designed
to enable such improvement. Second, matching $\mu$ or $v$ with
MSE or KL yields different per-step weights on the same velocity
residual. Sec.~\ref{sec:muv} examines when these weights matter
and uses this analysis to select the loss form. Third, querying
the reference doubles the frozen forward passes at every supervised step.
Sec.~\ref{sec:single-point} introduces a single-point variant
to reduce this cost.

\begin{figure*}[t]
\centering
\includegraphics[width=\textwidth]{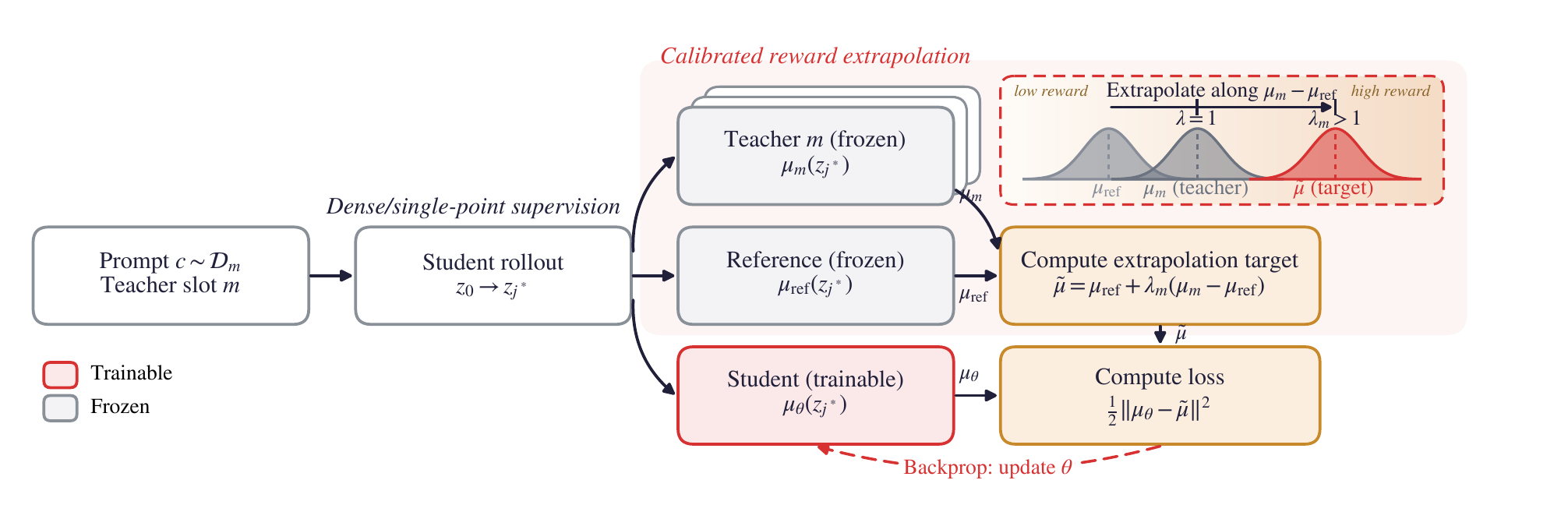}
\caption{\method{} training. Each iteration draws a teacher slot
and one query step, rolls the student out to that state, and regresses the
student's step mean onto the extrapolated target, which lies beyond the
teacher.}
\label{fig:method}
\end{figure*}

\subsection{Calibrated Reward Extrapolation}
\label{sec:care}

The ceiling of Eq.~\eqref{eq:opd} is a property of the target, not of
distillation itself. Every teacher here was produced by reward alignment, and
every alignment run started from the same frozen base model, which we call the
\emph{reference}. What such a run bought is visible as the difference between
the two: at any state, the teacher and the reference disagree on where to
move next, and that disagreement points along the reward. Its length, however,
is a choice made during the teacher's own training, not a property of the
direction. Distillation inherits that choice unchanged, since the target is
the teacher, so the student stops where the teacher stopped. Following the
direction $\lambda$ times as far instead places the target beyond the teacher.
Flow matching makes such a target exact rather than heuristic. Each sampling
step is a Gaussian transition, and the reference and the teacher differ only
in its mean, so scaling the reward this way leaves the step Gaussian and moves
its mean along the same difference. This holds at every noise level: the transition variance never enters the
extrapolation, and the mean shift takes its direction from the
teacher--reference difference alone, with $\lambda$ setting how far along it
the target moves.
Writing $\muref(z_j)$ for the denoising mean of
the reference at the \emph{same} on-policy state $z_j$ (all adapters disabled),
\method{} (Fig.~\ref{fig:method}) therefore replaces ``match the teacher'' with the
extrapolated per-step target (derived in Appendix~\ref{app:derivation})
\begin{equation}
\tilde{\mu}_{m,j}
=\muref(z_j)+\lambda_m\bigl(\muteacher(z_j)-\muref(z_j)\bigr),
\label{eq:care-target}
\end{equation}
with one scalar $\lambda_m$ per teacher, and the loss
$\mathcal{L}_{\text{\method}}$ replaces $\mu_m$ by $\tilde{\mu}_{m,j}$ in
Eq.~\eqref{eq:opd}. The mean shift $\muteacher(z_j)-\muref(z_j)$ is the
per-state increment that reward alignment bought, and $\lambda_m{>}1$ follows
it further than the teacher's own anchor allowed; setting $\lambda_m{=}1$
recovers DiffusionOPD \emph{exactly}. Training toward
Eq.~\eqref{eq:care-target} thus rescales the reward-to-anchor ratio the
teacher was trained under, rather than merely stretching a vector in state
space.

The algebra is structurally identical to classifier-free guidance, which
extrapolates between an unconditional and a conditional mean, and the analogy
supplies a useful prior: guidance-style extrapolation degrades when pushed far
off-manifold, so the coefficient must be calibrated per teacher rather than
simply enlarged. In implementation, $\lambda$ is carried \emph{per sample}
through mixed minibatches; rows with $\lambda{=}1$ reproduce the plain teacher
target bit-for-bit, and the reference forward is computed only for teachers
with $\lambda_m\neq 1$.

\subsection{Objective Form}
\label{sec:muv}
Eq.~\eqref{eq:weight-identity} reduces the choice of loss function to a choice of
per-step weights on a velocity residual. This equivalence also holds for
the extrapolated target in Eq.~\eqref{eq:care-target}, with the teacher
velocity replaced by $\tilde{v}_m=v_{\mathrm{ref}}+\lambda_m(v_m-v_{\mathrm{ref}})$.
The residual then becomes
$\delta_j=v_\theta(z_j)-\tilde{v}_m(z_j)$.
Crossing the matching target ($\mu$ vs.\ $v$) with the loss form (plain MSE vs.\ KL) gives a
$2{\times}2$ family, and our choice is $\mu$+MSE: the mean-matching MSE of
Eq.~\eqref{eq:opd} is kept unchanged. This section derives each member's weight
from the sampler schedule and shows exactly when the choice matters; the
ablations then confirm the choice empirically.

\begin{table}[t]
\centering
\small
\setlength{\tabcolsep}{3pt}%
\begin{tabular}{llc}
\toprule
objective & $w_j$ & weight on last two steps \\
\midrule
$v$+MSE          & $1$                                   & 22\% \\
$v$+KL           & $1/\sigma_{t,j}^{2}$                  & 69\% \\
$\mu$+MSE (ours) & $\Delta\sigma_j^{2}$                  & 69\% \\
$\mu$+KL         & $\Delta\sigma_j^{2}/\sigma_{t,j}^{2}$ & 92\% \\
\bottomrule
\end{tabular}
\caption{Per-step weights for the $2{\times}2$ objective family.
Each loss is $\mathcal{L}_j=w_j\lVert\delta_j\rVert^{2}$ up to a
step-independent constant. The two KL-weighted objectives use the
schedule-derived variance factor $\sigma_{t,j}^{2}\propto\sigma_j/(1-\sigma_j)$.
At $j{=}0$, we replace $\sigma_0$ with $\sigma_1$ in the denominator
to avoid division by zero.
The last column gives the share of total weight assigned to the last two
supervised steps, $(w_7+w_8)/\sum_{j=0}^{8}w_j$.}
\label{tab:weights}
\end{table}

\paragraph{The four losses and their per-step weights.}

All four objectives in the $2\times2$ family reduce to the same canonical weighted regression loss $
w_j\lVert \delta_j\rVert_2^2$, where $\delta_j$ is the residual between the model prediction and the extrapolated target field at sampler step $j$. The objectives therefore differ only in how they choose the per-step weight $w_j$. The distinction matters because the sampler's step widths are
strongly non-uniform: under the shifted schedule ($s{=}3$, $T{=}10$) they grow
from $\Delta\sigma_0{=}0.040$ at the highest-noise step to
$\Delta\sigma_8{=}0.269$ at the last trained one ($\kappa$ truncates
$\Delta\sigma_9{=}0.009$). The sampler allocates many small integration steps to the high-noise region, where the model determines global layout, object placement, and coarse scene structure. By contrast, it moves through the low-noise, near-image region using only a few large steps. In that region, the sample is already close to the final image and the velocity field varies relatively slowly.
The two KL-weighted members adopt the inverse-variance weighting motivated
by the KL objective in prior OPD work \citep{li2026diffusionopd}.\footnote{%
For Gaussian transitions with shared isotropic covariance, the KL divergence
reduces exactly to an inverse-variance-weighted squared mean error.
With deterministic Euler rollouts, we apply the corresponding weighting to
either the mean or velocity residual using the schedule-derived variance
factor in Table~\ref{tab:weights}.}
The multi-teacher results in Table~\ref{tab:muv} support our choice of
$w_j=\Delta\sigma_j^{2}$.

\paragraph{When does the weighting matter?}
All four objectives penalize the same residuals and differ only in the per-step
weights $w_j$, and the weights matter only when the targets cannot all be met.
If some student $\theta^{*}$ matches every target at every visited state (the
targets are \emph{realizable}), it drives every term to zero and is therefore
optimal for \emph{any} positive weights, so the weighting can change how fast
training gets there, but not where it ends. If no student can match them all, the loss must trade
errors between targets, the weights set that trade, and different weightings
yield different students.

Which case applies is not known in advance. A single teacher at $\lambda{=}1$
is realizable by construction, since the student can adopt the teacher's LoRA
parameters; beyond $\lambda{=}1$, or with several teachers, neither case is
guaranteed. This gives a prediction that we test in
Sec.~\ref{sec:ablations}: the weightings tie when the targets are compatible
and differ when they conflict.

\subsection{Single-Point Supervision}
\label{sec:single-point}
Extrapolation doubles the frozen forward passes of every supervised step
(teacher and reference). To offset this cost, we also introduce a single-point
variant that supervises only one step per rollout.
Supervising one sampled noise level per training example is the norm across
distillation \citep{yin2024one,poole2023dreamfusion,song2023consistency};
dense per-step trajectory supervision is specific to OPD, where DanceOPD
\citep{zhou2026danceopd} first brought single-query supervision.
Our variant keeps the single-query form but places the
per-step weight differently. By Sec.~\ref{sec:muv} the selected weight (the
$\Delta\sigma_j^{2}$ of $\mu$+MSE) already lives in the loss. The query
distribution is therefore a separate axis, and we leave it \emph{uniform},
\begin{equation}
j^{*}\sim\mathcal{U}\{0,\dots,K-1\},\qquad
\mathcal{L}=\tfrac{1}{2}\bigl\lVert
\mu_\theta(z_{j^*})-\tilde{\mu}_{m,j^*}\bigr\rVert^2 ,
\label{eq:single-point}
\end{equation}
computing the teacher \emph{and} reference means only at $j^{*}$.

\paragraph{Unbiasedness.} Let $\mathcal{L}_j$ denote the per-step loss in
Eq.~\eqref{eq:opd} with $\mu_m$ replaced by $\tilde{\mu}_{m,j}$.
Uniform sampling yields an unbiased estimator of the average per-step
gradient under dense supervision,
\begin{equation}
\mathbb{E}_{j^{*}\sim\,\mathcal{U}}\bigl[\nabla_{\theta}\mathcal{L}\bigr]
=\frac{1}{K}\sum_{j=0}^{K-1}\nabla_{\theta}\mathcal{L}_{j}
=\frac{1}{K}\,\nabla_{\theta}\mathcal{L}_{\mathrm{dense}}.
\label{eq:unbiased}
\end{equation}
Single-point thus changes the \emph{estimator}, not the objective. The
remaining factor $1/K$ folds into the learning rate. The two estimators
therefore differ only in variance and cost.

\paragraph{Redundancy and break-even.} A dense rollout contributes $K$ per-step
gradients that are not independent. These gradients all share the prompt, the
initial noise, and the trajectory prefix. As in DanceOPD
\citep{zhou2026danceopd}, we model them with per-step variance $\sigma_g^{2}$ and
pairwise correlation $\rho$. Their average then has the equicorrelation variance
\begin{equation}
\operatorname{Var}\Bigl(\tfrac{1}{K}\textstyle\sum_{j}g_{j}\Bigr)
=\frac{\sigma_g^{2}}{K}\bigl(1+(K{-}1)\rho\bigr),
\label{eq:bundle-var}
\end{equation}
so a dense bundle has an \emph{effective sample size (ESS)} of only
\begin{equation}
\operatorname{ESS}(\rho)=\frac{K}{1+(K{-}1)\rho}
\label{eq:ess}
\end{equation}
independent samples ($K$ at $\rho{=}0$, one at $\rho{=}1$); single-point drops
exactly this redundancy. Whether a dense bundle earns its extra cost reduces to
comparing the two information rates per unit cost,
\begin{equation}
R_{\mathrm{dense}}(\rho)=\frac{\operatorname{ESS}(\rho)}{C_{\mathrm{dense}}},
\qquad
R_{\mathrm{single}}=\frac{1}{C_{\mathrm{single}}},
\label{eq:rates}
\end{equation}
with $C_{\mathrm{dense}}$ and $C_{\mathrm{single}}$ the per-rollout costs. The
two rates cross at the break-even correlation
$\rho^{*}=\bigl(K\,C_{\mathrm{single}}/C_{\mathrm{dense}}-1\bigr)/(K{-}1)$.
In Sec.~\ref{sec:efficiency}, we evaluate this trade-off using measured costs
and gradient correlations. Since the loss touches only the prefix
$z_{0:j^{*}}$, the rollout can also stop at $j^{*}$ (Algorithm~\ref{alg:care}).

\begin{algorithm}[t]
\caption{\method{} training (single-point)}
\label{alg:care}
\begin{algorithmic}[1]
\REQUIRE frozen base $\theta_0$ and teachers $\{\Delta\theta_m\}$; per-teacher
budgets $\{\lambda_m\}$; student LoRA $\theta$
\FOR{each optimizer step}
\STATE draw one query step $j^{*}\sim\mathcal{U}\{0,\dots,K{-}1\}$
\hfill (shared by the batch)
\FOR{each rollout in the batch}
\STATE $m\leftarrow$ next teacher (round-robin);\; $c\sim\mathcal{D}_m$
\STATE roll out prefix $z_{0:j^{*}}$ under $\pi_\theta$ \hfill (no grad; stop at $j^{*}$)
\STATE query frozen means $u_m{=}\mu_m(z_{j^{*}})$, $u_r{=}\muref(z_{j^{*}})$
\hfill ($2{+}2$ CFG passes)
\STATE form target $\tilde{\mu}{=}u_r+\lambda_m(u_m-u_r)$ \hfill ($\lambda_m{=}1$: plain OPD)
\STATE accumulate $\nabla_\theta\tfrac{1}{2}\lVert\mu_\theta(z_{j^{*}})-\tilde{\mu}\rVert^{2}$
\ENDFOR
\STATE update $\theta$
\ENDFOR
\end{algorithmic}
\end{algorithm}

\section{Experiments}
\subsection{Setup}
\paragraph{Models and training.}
We follow the DiffusionOPD setting. SD3.5-Medium \citep{sd3} is the frozen base,
the student is a LoRA \citep{lora} of rank~32, and the teachers are the three
officially released task-specific LoRA adapters \citep{li2026diffusionopd}. The OCR teacher (visual
text rendering) is trained with GRPO-Guard \citep{wang2025grpo} on the OCR reward, and the GenEval
teacher (compositional generation) with DiffusionNFT \citep{diffusionnft} on the
GenEval reward \citep{geneval}, each
on its Flow-GRPO prompt split \citep{NEURIPS2025_3a10c465}. The aesthetics teacher is itself a
\emph{multi-reward} product, trained with GRPO-Guard on an equally weighted
(1:1:1) mixture of PickScore \citep{pickscore}, ClipScore
\citep{hessel2021clipscore}, and HPSv2.1 \citep{hpsv2} over Pick-a-Pic prompts.
When calibrating and
evaluating extrapolated students we treat PickScore as the primary preference
readout, since it is the direct human-preference model; the full preference
suite is reported throughout. Training
rolls out $T{=}10$ deterministic Euler steps at $512^2$ with CFG $4.5$; teacher
slots alternate round-robin over the three task prompt distributions. The
per-teacher extrapolation budgets are $\lambda=(1.25,2,2)$ for the aesthetics,
OCR, and GenEval teachers, set by a short trained sweep
(Appendix~\ref{app:grid}) and shared by every \method{} result in the main
text. The DiffusionOPD baseline is this pipeline with $\lambda_m{=}1$ for every
teacher, i.e., Eq.~\eqref{eq:opd}.
All runs share one seed and identical optimization hyperparameters, so
comparisons differ only in the intervention under test; the residual
run-to-run variation this leaves is quantified below. Each configuration trains on
$4\times$GH200 for a fixed wall-clock budget with checkpoints every 30 steps.

\paragraph{Evaluation.}
We evaluate with the official reward implementations and checkpoints (PickScore,
ClipScore, HPSv2.1, LAION-Aesthetic, ImageReward, PaddleOCR, Mask2Former-GenEval) on
the full official prompt sets (2{,}048 / 1{,}018 / 2{,}212 prompts for the
preference / OCR / GenEval suites), sampling 40 steps at CFG $4.5$. Our scorer
stack reproduces the DiffusionOPD paper's teacher numbers exactly under its own
DrawBench \citep{NEURIPS2022_ec795aea} protocol (e.g., aesthetics-teacher PickScore $24.02$ vs.\ $24.02$).
UnifiedReward is omitted for toolchain reasons; we
report the remaining seven metrics. These metrics play three distinct roles.
OCR and GenEval measure the two structured tasks, and PickScore is the primary
preference readout; ClipScore and HPSv2.1 are the remaining components of the
aesthetics teacher's training mixture; Aesthetic and ImageReward are optimized
by no teacher and no student in this study, and serve as \emph{held-out
detectors of reward hacking}, which would inflate the trained metrics while
these collapse.

\begin{table*}[t]
\centering
\small
\setlength{\tabcolsep}{3.8pt}%
\begin{tabular}{lcccccccc}
\toprule
Model & PickScore & ClipScore & HPSv2.1 & Aesthetic & ImageReward & OCR (\%) & GenEval (\%) & Time \\
\midrule
SD3.5-M base            & 21.79 & 28.82 & 29.65 & 5.97 & 1.05 & 55.48 & 64.27 & --- \\
Teachers (own task)     & 23.70 & 30.64 & 36.97 & 6.67 & 1.61 & 93.77 & 95.08 & --- \\
\midrule
DiffusionOPD            & \textbf{23.69} & \textbf{30.55} & 36.83 & 6.66 & \textbf{1.60} & 93.29 & 95.32 & $3.9$h \\
DanceOPD                & \textbf{23.68} & \textbf{30.52} & 36.68 & 6.65 & 1.59 & 93.54 & 93.23 & $2.0$h \\
Flow-OPD                & 23.44 & 30.17 & 35.46 & 6.58 & 1.54 & 90.30 & 94.68 & $23.1$h \\
\midrule
\method{} (ours, dense)        & \textbf{23.70} & \textbf{30.50} & \textbf{37.16} & \textbf{6.72} & \textbf{1.61} & \textbf{95.09} & \textbf{97.00} & $4.1$h \\
\method{} (ours, single-point) & \textbf{23.68} & \textbf{30.51} & 37.07 & \textbf{6.71} & \textbf{1.60} & \textbf{95.01} & \textbf{97.19} & $1.3$h \\
\bottomrule
\end{tabular}
\caption{Main results (raw metric scales, full official prompt sets). Each
system is reported at the converged checkpoint of its training run (the
plateau of its quality--time curve in Fig.~\ref{fig:curves}), together with the
wall-clock needed to reach it; matched-step and matched-wall-clock
comparisons appear in Table~\ref{tab:main-full}. Bold marks the
best value in each column among the distilled students, together with every
value within evaluation noise of it ($2\sigma_{\mathrm{eval}}$; Setup).
\method{} surpasses the teachers and every baseline on both structured tasks
at no preference cost, and the single-point variant matches the dense student
at the lowest training cost in the table; larger per-teacher budgets extend
the records further (Appendix~\ref{app:grid}).}
\label{tab:main}
\end{table*}

\paragraph{Noise floor.}
We measure the uncertainty of the pipeline at both stages. \emph{Evaluation
noise}: generation at evaluation time is stochastic, and three independent
evaluations of one checkpoint give $\sigma_{\mathrm{eval}}\!\approx\!0.01$
(PickScore, raw scale), $0.19$pp (OCR), and $0.25$pp (GenEval); the remaining
preference metrics sit at $\sigma_{\mathrm{eval}}\!\approx\!0.04$ (ClipScore),
$0.03$ (HPSv2.1), $0.006$ (Aesthetic), and $0.004$ (ImageReward).
\emph{Run-to-run variability}: an independently seeded dense run lands within
$2\sigma_{\mathrm{eval}}$ of the original on every metric, while three
single-point runs of one configuration (identical seed) spread by up to
$1.5$pp OCR and $0.6$pp GenEval; kernel nondeterminism, not the seed, is the
dominant source. Throughout, differences below $2\sigma_{\mathrm{eval}}$ are
reported as ties, and comparisons involving single-point arms are additionally
judged by paired per-prompt $t$-tests with the replicate spread as the
resolvability threshold (Ablations).

\subsection{Main Results: Students Beyond Teachers}
\label{sec:results}
Table~\ref{tab:main} reports each system at the converged checkpoint of its
run together with the wall-clock cost of reaching it; matched-step and
matched-wall-clock comparisons appear in Table~\ref{tab:main-full}.
Figure~\ref{fig:radar} shows the seven-metric profiles (left) and joint
performance on the three primary metrics (right) at the same checkpoints.
We also evaluated DiffusionNFT \citep{diffusionnft} as a multi-reward RL
baseline under matched rewards and evaluation. It takes substantially longer to
train and lands below every OPD system; as a different training paradigm at
a very different operating point, its trajectory is reported separately in
Fig.~\ref{fig:curves} and Table~\ref{tab:main-full}.

\paragraph{Calibrated extrapolation.}
\method{} surpasses its teachers on both structured tasks at
no preference cost. It moves beyond the teachers themselves, OCR
$95.1$ vs.\ $93.8$ and GenEval $97.0$ vs.\ $95.1$, and with them past every
baseline in Table~\ref{tab:main} ($+1.6$pp OCR and $+1.7$pp GenEval over the
strongest baseline). On the preference objective, PickScore lands exactly at
the teacher's level ($23.70$) and remains the top value in the table. The
asymmetry reflects how the teachers were built: each was aligned in a separate
RL run with its own strategy and reward function, so the teachers arrive
saturated to different degrees. For the near-saturated preference direction,
the mild budget $\lambda_{\mathrm{aes}}{=}1.25$ buys limited room beyond the
teacher; under composition, this room absorbs the preference degradation that
the two structured pushes would otherwise impose, so PickScore holds at the
teacher's level instead of paying a composition cost.

\paragraph{Calibration cannot distinguish bundled rewards.}
Per-teacher calibration thus resolves the trade-offs \emph{between} teachers;
its natural boundary lies \emph{inside} a teacher that was trained on several
rewards at once. The aesthetics teacher jointly optimizes three preference
rewards (Setup), and under the calibrated budget HPSv2.1 moves past the teacher
($+0.19$, $\gg\!2\sigma_{\mathrm{eval}}$) while ClipScore stays $0.5\%$ below
it ($30.50$ vs.\ $30.64$): a single $\lambda_{\mathrm{aes}}$ scales the
bundled direction and cannot re-weight its internal components, so the mixture
rewards that retain headroom (HPSv2.1) benefit from the shared budget while the
most saturated one (ClipScore) does not. Reaching every component would require
decomposing the teacher into per-reward directions, which the per-teacher
formulation deliberately does not attempt.

\paragraph{No reward hacking.}
Gains of this size invite the suspicion that the students exploit their reward
models; the held-out detectors rule it out. Aesthetic and ImageReward (Setup)
hold at the teacher's level in both \method{} rows (Aesthetic
$6.71$--$6.72$ vs.\ the teacher's $6.67$; ImageReward within $0.01$ of $1.61$)
while the trained structured metrics jump by $1.2$--$2.1$pp; Aesthetic stays
above every baseline, and ImageReward matches the best baseline to within
$0.01$. Generated samples from the systems in Table~\ref{tab:main} are shown in Appendix~\ref{app:samples}.

\subsection{Training Toward the Target Beats Extrapolating at Inference}
\label{sec:frontier}
Could one skip training and extrapolate at \emph{inference} time? At identical
budgets $\lambda{=}(1.25,2,2)$, multi-reward and without task routing, sampling
the extrapolated field $v_{\mathrm{ref}}+\sum_m\lambda_m(v_m-v_{\mathrm{ref}})$
is uniformly worse than the trained \method{} student. Lacking any mechanism
to correct off-manifold error, it stays near the base on preference ($21.9$
vs.\ base $21.8$) and far below the teachers on the structured tasks (OCR
$84.0$ vs.\ $93.8$; GenEval $90.4$ vs.\ $95.1$), while paying $M{+}1$ forward
passes at \emph{every} sampling step. \method{} requires only one training
run, after which inference evaluates only the student at each step.
Two controls close the comparison from either side. Granting the
inference-time system every advantage (single-teacher oracle routing, each
task served by its own teacher's field at that task's own best $\lambda$)
still leaves the trained student matching or beating the field's per-task
optima. Conversely, training with the weight-space optima
$\lambda{=}(1,2,1.25)$ does not outperform the calibrated student on any
primary metric. These optima therefore do not directly transfer to training.
Appendix~\ref{app:landscapes} reports the inference-time and weight-space
comparisons. Table~\ref{tab:ofat-full} reports the trained control.

We read the gap mechanistically: past the realizable set the extrapolated
target stops being a destination and acts as a \emph{directional loss weight},
so SGD saturates the student at the boundary of the coherent-output manifold
rather than tracking the target beyond it. Zero-training probes therefore bound
the search; only trained sweeps set the values.

\subsection{Efficiency of Single-Point Supervision}
\label{sec:efficiency}
Figure~\ref{fig:curves} plots reward against \emph{measured} training
wall-clock time for runs starting from the same base model.
Table~\ref{tab:eff} reports wall-clock time, forward-equivalent counts,
supervision throughput, and endpoint scores. Appendix~\ref{app:eff}
details the cost calculation.

\paragraph{The ceiling is unchanged.}
Dense and single-point variants of the same $\lambda$ configuration converge to
statistically indistinguishable endpoints (Pick/OCR/GenEval
$23.70/95.1/97.0$ vs.\ $23.68/95.0/97.2$): supervision density does not set the
quality ceiling; $\lambda$ does.

\paragraph{Information-rate accounting.}
Across the three teachers, we measure within-trajectory gradient correlations
$\hat\rho\in\nobreak[0.151,0.275]$ (Table~\ref{tab:rho}). The cost ratio is
$C_{\mathrm{dense}}/C_{\mathrm{single}}\approx\nobreak 3.1$
($19.7$ vs.\ $6.4$\,s per update).
With $K{=}9$, this places the break-even correlation at $\rho^{*}{=}0.24$,
inside the measured range.
Substituting these measurements into Eqs.~\eqref{eq:ess} and~\eqref{eq:rates}
yields
\begin{equation}
r(\hat\rho)=\frac{R_{\mathrm{single}}}{R_{\mathrm{dense}}(\hat\rho)}
\in[0.76,1.10].
\label{eq:rate-ratio}
\end{equation}
This indicates that dense and single-point supervision achieve comparable
information rates with full rollouts, consistent with their overlapping
quality--time curves in Fig.~\ref{fig:curves}.

Single-point supervision also allows early termination at the sampled query
step. This reduces the expected computational cost from $30$ to $20$
forward-equivalent units per rollout. This gives a theoretical speedup factor
of $30/20{=}1.5$. The $1.45\times$ speedup we observe in update throughput
is consistent with this theoretical result.

\subsection{Ablations}
\label{sec:ablations}
All ablations are evaluated on the \emph{full} test sets at two checkpoints, and
differences are judged by paired per-prompt $t$-tests on the shared prompt sets
($n{=}2048/1018/2212$ prompts for preference/OCR/GenEval; the paired standard error
of a comparison is $\pm0.008$ raw PickScore, $\pm0.47$pp OCR, $\pm0.44$pp GenEval).
Tables report the $t$ statistic; at these sample sizes $|t|\ge 2$ corresponds to
$p<0.05$ (two-sided).

\subsubsection{Objective Form.}
Sec.~\ref{sec:muv} predicts that the step weighting does not matter when the
targets are compatible and matters when they conflict. We test this by training all four
members of the weight family at the calibrated budgets: our objective ($\mu$+MSE), its unweighted
counterpart ($v$+MSE, dividing the residual by $\Delta\sigma_j$ with everything
else unchanged), and the two KL-weighted members ($\mu$+KL and $v$+KL, dividing
each step's loss by $\sigma_{t,j}^{2}$); all arms are compared at matched steps
(Tables~\ref{tab:muv} and~\ref{tab:muv-full}). The results support this prediction. With a single teacher
all four members are statistically indistinguishable (Table~\ref{tab:muv},
last column: OCR teacher only at $\lambda{=}2$, own-task OCR
$95.1$--$95.6$, every pairwise $|t|\le1.1$ at both checkpoints; the family
spread is a third of the replicate spread).
Under multi-teacher composition, $\mu$+MSE consistently outperforms
$v$+MSE on the three primary metrics across all three $\lambda$
configurations and both checkpoints (Table~\ref{tab:muv-full}).
At the calibrated budgets, it also achieves the best overall performance
among the four objectives (Table~\ref{tab:muv}).
These results are consistent with conflicting targets under multi-teacher
composition and support retaining the weighting already induced by
Eq.~\eqref{eq:opd}.

\begin{table}[t]
\centering
\small
\setlength{\tabcolsep}{1.5pt}%
\begin{tabular}{llccccc}
\toprule
 & & \multicolumn{4}{c}{multi-teacher} & single \\
\cmidrule(lr){3-6}\cmidrule(lr){7-7}
objective & per-step weight & Pick & HPS & OCR & GenEval & OCR \\
\midrule
$\mu$+MSE (ours) & $\Delta\sigma_j^{2}$                & \textbf{23.68} & \textbf{37.1} & \textbf{95.0} & \textbf{97.2} & 95.2 \\
$\mu$+KL         & $\Delta\sigma_j^{2}/\sigma_{t,j}^{2}$   & 23.60 & 36.6 & \textbf{95.2} & 92.6 & 95.1 \\
$v$+KL           & $1/\sigma_{t,j}^{2}$                    & 23.67 & 37.0 & 94.3 & 96.7 & 95.6 \\
$v$+MSE          & $1$                                 & 23.59 & 36.6 & 94.3 & 96.1 & 95.3 \\
\midrule
\multicolumn{2}{l}{\begin{tabular}[t]{@{}l@{}}run-to-run spread\\(ours, identical seed)\end{tabular}} & 0.02 & 0.10 & 1.5 & 0.6 & --- \\
\bottomrule
\end{tabular}
\caption{The $2{\times}2$ objective family at step 751.
At the calibrated multi-teacher budgets, $\mu$+MSE leads on PickScore,
HPSv2.1, and GenEval. Bold marks the best score in each multi-teacher
column. We bold both OCR leaders because their $0.2$pp gap is well within
the run-to-run spread (bottom row, three replicates).
The last column reports OCR for the single-teacher control ($\lambda{=}2$).
All four objectives tie (spread $0.5$pp, every pairwise $|t|\le1.1$),
as predicted in Sec.~\ref{sec:muv}.}
\label{tab:muv}
\end{table}

\subsubsection{Query-Step Distribution.}
\label{sec:qpos}
With the step weighting settled by the objective, single-point supervision
leaves one distribution free: which step $j^{*}$ each rollout is queried at. Our default draws one uniform $j^{*}$ per sampling
batch, which keeps the per-rollout marginal uniform and every batch pure in
$j$. At the calibrated $\lambda$s and the $\mu$ objective we ablate both
properties against four alternatives: per-sample uniform draws (same marginal,
mixed batches) and per-sample Beta-biased draws toward low noise, the middle,
and high noise, each judged at checkpoints $331$ and $751$
(Tables~\ref{tab:qpos} and~\ref{tab:qpos-full}). The default is the measured optimum and no
alternative improves on it on any metric at either checkpoint. The
composition penalty falls hardest on GenEval, where every alternative loses
detectably ($t$ from $-5.0$ to $-20.4$) and the low-noise bias, the
DanceOPD prior, is the worst arm ($93.3$ vs.\ $97.2$); the high-noise bias
instead costs preference ($t{=}{-}8.4$). Under the objective selected above, no
further adjustment of where training queries the trajectory is needed: biasing
the queries toward any noise region only degrades composition.

\section{Conclusion}

We presented \method. To our knowledge it is the first method to place an
extrapolated target beyond the teacher in multi-reward flow-model
distillation, with one calibrated budget per teacher arbitrating the
trade-offs between them. Two design choices support the target: the objective
is selected from a family of per-step weightings on one shared velocity
residual, and the student is supervised at a single uniformly drawn query
state. The resulting gradient is an unbiased estimate of the average per-step
gradient under dense supervision, and the rollout can stop at the query state.

On SD3.5-M with three reward teachers, the calibrated student surpasses every
teacher on the structured tasks without giving up preference alignment, shows
no sign of reward hacking on rewards held out from training, and outperforms
every flow-model on-policy distillation baseline we compare against, setting a
new \textbf{state-of-the-art} for multi-reward on-policy distillation. The
single-point variant reaches the same level at a fraction of the supervision
cost.

\section*{Ethical Statement}
Calibrated extrapolation follows the direction reward alignment gave each
teacher and goes further along it, so it amplifies whatever the reward model
encodes, including the documented aesthetic and demographic biases of
human-preference models. Our held-out detectors check for reward hacking but do
not audit fairness, so a model trained this way should be re-audited rather
than assumed to inherit its teachers' safety properties.

\section*{Acknowledgments}
The authors acknowledge the use of resources provided by the Isambard-AI
National AI Research Resource (AIRR) \citep{mcintoshsmith2024isambard}.
Isambard-AI is operated by the University of Bristol and is funded by the UK
Government's Department for Business, Innovation, Science and Trade (DBIST) via
UK Research and Innovation; and the Science and Technology Facilities Council
\mbox{[ST/AIRR/I-A-I/1023]}.

\bibliography{refs}

\appendix
\setcounter{equation}{0}
\renewcommand{\theequation}{\thesection\arabic{equation}}
\section{Generated Samples}
\label{app:samples}
All systems are sampled under one shared protocol: the same prompt and the
\emph{same initial noise} (a fixed per-sample seed) for every model, $40$
sampling steps at CFG $4.5$, so any visual difference is attributable to the
model rather than the draw. The systems shown are those of
Table~\ref{tab:main} in the main paper: the SD3.5-M base, the task's own
teacher, DiffusionOPD, DanceOPD, Flow-OPD, and \method{} (dense and
single-point).

\subsection{Preference (PickScore)}
\begin{figure*}[p]
\centering
\includegraphics[width=0.9\textwidth]{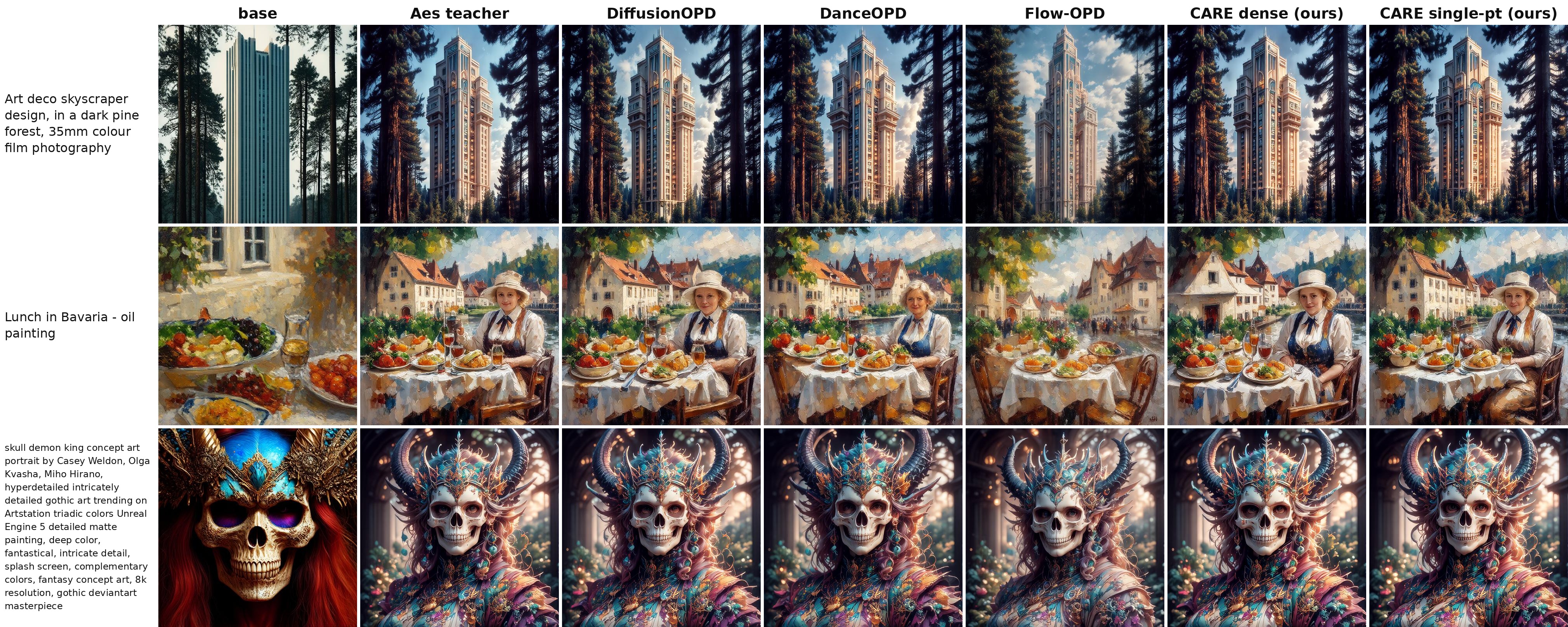}
\caption{Preference samples: one prompt per row (first column), one system per column.}
\label{fig:media-pick}
\end{figure*}

PickScore judges predicted human preference: which image a person would pick
for the prompt. The scorer is PickScore~v1, trained on human pairwise choices
from the Pick-a-Pic dataset; prompts are free-form user prompts, and scores are
on the main paper's scale. It is a learned proxy for preference rather than
ground truth. Figure~\ref{fig:media-pick} shows three prompts.

\subsection{Visual Text Rendering (OCR)}
\begin{figure*}[p]
\centering
\includegraphics[width=0.9\textwidth]{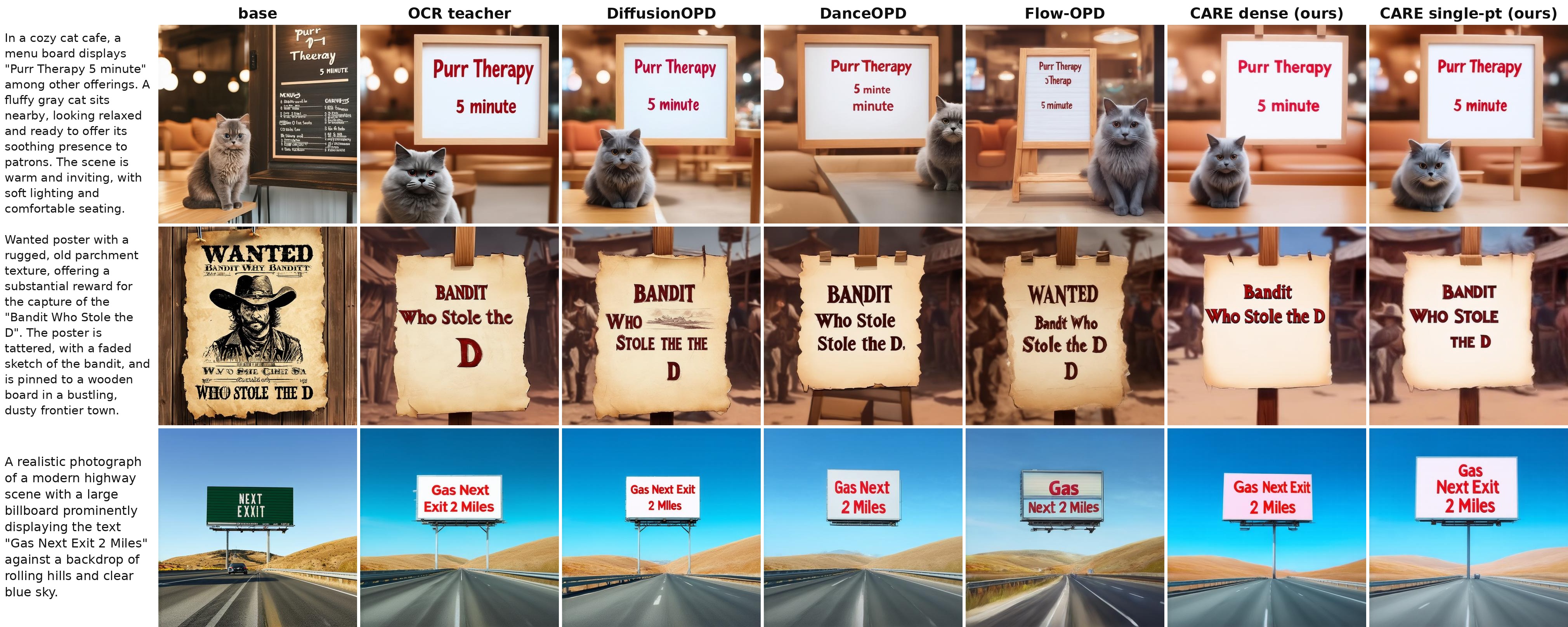}
\caption{Text-rendering samples: one prompt per row (first column), one system per column.}
\label{fig:media-ocr}
\end{figure*}

OCR judges text fidelity: whether the exact quoted string in the prompt is
rendered legibly. An OCR engine (PaddleOCR) reads the generated image, and the
score is one minus the normalized edit distance to the requested string
($100$ = rendered completely and legibly). Typography, layout, and overall image
quality do not enter the score, so the image this task rewards most is the one
whose text reads back best, not necessarily the most visually pleasing one.
Figure~\ref{fig:media-ocr} shows three prompts.

\subsection{Compositional Generation (GenEval)}
\begin{figure*}[p]
\centering
\includegraphics[width=0.9\textwidth]{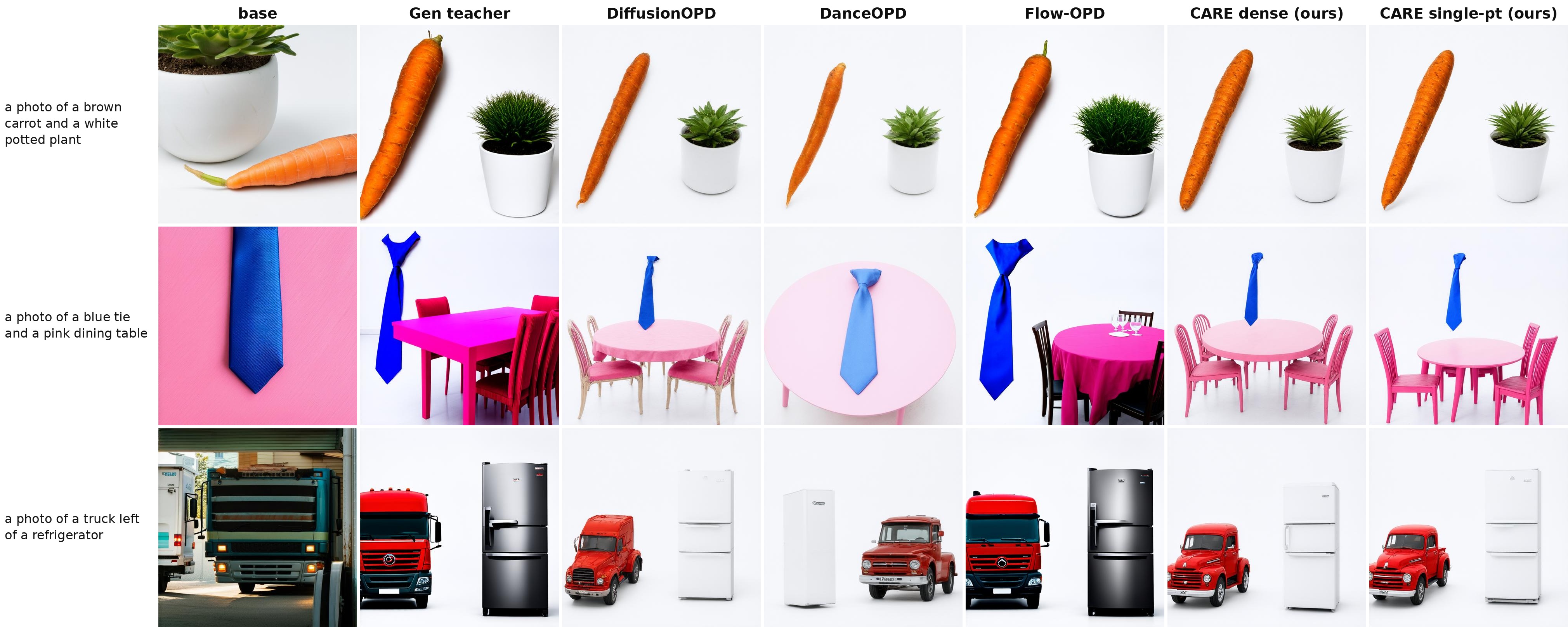}
\caption{Compositional samples: one prompt per row (first column), one system per column.}
\label{fig:media-geneval}
\end{figure*}

GenEval judges compositional correctness: whether the image contains what the
prompt states. An object detector verifies the prompt's requirements (object
identity, count, color, relative position, attribute binding), and the score is
the fraction satisfied. The score is blind to aesthetics: a plain image with
the right objects in the right arrangement outscores a beautiful image with the
wrong count. Figure~\ref{fig:media-geneval} shows three prompts.

\section{Technical Appendix}

\subsection{Computing Infrastructure}
\label{app:compute}
All experiments ran on a Slurm-managed GPU cluster. Each compute node carries
four NVIDIA GH200 superchips (reported device name \texttt{NVIDIA GH200 120GB}),
each pairing a 72-core NVIDIA Grace CPU (Arm Neoverse V2) with one Hopper GPU,
giving 288 CPU cores and 460\,GB of host memory per node. Every training run in
this paper, ours and every baseline, uses one such node with 4 GPUs under
Accelerate data parallelism with fp16 mixed precision; checkpoint evaluation
runs on the same node type. All wall-clock figures in the main paper and this
appendix (Table~\ref{tab:eff}, Fig.~\ref{fig:curves}, Table~\ref{tab:main-full})
were measured on this configuration.

The software stack is Linux on aarch64 with Slurm scheduling; Python 3.10.20;
PyTorch 2.10.0 with CUDA 12.6; diffusers 0.32.2; transformers 4.49.0; peft
0.14.0; accelerate 1.13.0; numpy 2.2.6. Reward and metric scoring runs in a
separate, isolated environment so that scorer dependencies stay out of the
training stack, using paddlepaddle 3.0.0 with PaddleOCR 2.9.1 for the OCR
metric; the remaining scorers (PickScore, HPSv2.1, ClipScore, Aesthetic,
ImageReward, GenEval) use the public checkpoints named in the main paper's
Setup.

\subsection{Extended Related Work}
\label{app:related}

\subsubsection{Reward Alignment of Diffusion Models.}
Pretrained diffusion and flow models optimize a denoising objective rather than
the qualities users actually want, and many of those qualities (human preference,
legible text rendering, compositional correctness) are only available as
\emph{non-differentiable} rewards, out of reach of supervised fine-tuning.
Reinforcement learning entered to close this gap. Policy-gradient methods treat
the denoising chain as an MDP and optimize arbitrary rewards
\cite{black2024training, fan2023dpok}, and group-relative variants brought this to flow-matching
backbones at scale \cite{NEURIPS2025_3a10c465, xue2025dancegrpo}. A parallel line
backpropagates through sampling when the reward \emph{is} differentiable
\cite{clark2024directly, prabhudesai2023aligning, xu2023imagereward}, while preference optimization on offline
pairs and reward-ranked fine-tuning sidestep policy gradients altogether
\cite{wallace2024diffusion, dong2023raft}. These methods align one
reward well, and our teachers are themselves their products. What they do not
solve is composition. Several rewards can be optimized in one run by
scalarizing them into a single advantage \citep{diffusionnft}, but the
conflicting gradients still couple through shared parameters, and the resulting
interference and seesaw dynamics are the problem the next line addresses.

\subsubsection{On-Policy Distillation for Multi-Reward Composition.}
If joint multi-reward RL interferes, the remedy is to decouple it by training one
specialist teacher per target capability and then integrating the specialists
into a single student. Naive weight merging of the specialists degrades their capabilities, so
the integration itself must be learned. On-policy distillation does this by
querying the teachers \emph{on the student's own rollouts}, which yields a
reverse-KL objective free of off-policy mismatch. DiffusionOPD
\cite{li2026diffusionopd} established this recipe for diffusion with dense
per-step mean matching and serves as our baseline. DanceOPD
\cite{zhou2026danceopd} composes generation and editing capability fields with a
velocity-MSE loss at low-noise-biased single query states. Flow-OPD
\cite{fang2026flow} instead uses policy-gradient machinery with a per-step
KL-to-teacher reward. Efficiency within this family comes from training on
coarse schedules while inferring fine \cite{NEURIPS2025_3a10c465} and from sparse query
states \cite{zhou2026danceopd}, supervision defaults that we revisit and correct
in our single-point design. What no member of this line escapes, however, is the
teacher itself. The distillation target \emph{is} the teacher, so the student's
quality is tied to, and capped by, what each specialist already achieves.
Integration is solved, but the ceiling is inherited.

\subsubsection{Extrapolation from Guidance to Weights to Targets.}
Taking a model \emph{beyond} the capability it was given is a long-standing goal,
and the recurring answer is extrapolation. An aligned model encodes a known
improvement direction, and the KL anchor in its training sets how far along that
direction it moved. What remains open is how much farther the direction can be
followed without additional training.
Classifier-free guidance is the oldest instance. It extrapolates affinely
between the unconditional and conditional fields at inference time, sampling
from $v_\varnothing+\alpha(v_c-v_\varnothing)$ \cite{ho2022classifier}. ExPO
applies the same algebra in \emph{weight} space for LLMs by forming
$\theta_1+\alpha(\theta_1-\theta_0)$, finds the coefficient by cheap dev-set
search, and observes that optimal coefficients shrink as alignment converges
\cite{zheng2025model}. Task arithmetic composes such weight deltas across skills
\cite{ilharco2022editing}. DanceOPD touches the same structure from the
distillation side. It treats the CFG-guided field as one more capability field
and \emph{absorbs} it into the student, though at the standard guidance scale,
without calibrating or deliberately exceeding it \cite{zhou2026danceopd}.
For LLMs, Yang et al.\ cast on-policy distillation as KL-regularized RL
and upweight the teacher's implicit reward to move the target beyond the
teacher \cite{yang2026learning}. They use one reward multiplier across
teachers. Normalizing the resulting sequence-level distribution requires
summing over all possible sequences, so they optimize the objective with
a policy gradient. At the token level, normalization over the vocabulary
is tractable. AlignDistil extrapolates between standard and reverse DPO
logits to construct a token-adaptive distribution for KL distillation
\cite{zhang2025aligndistil}.

\method{} applies the reward tilt to individual flow-matching transitions.
For Gaussian transitions with shared covariance, the distribution
proportional to $p_{\mathrm{ref}}^{1-\lambda}p_m^{\lambda}$ is Gaussian
with mean $\muref+\lambda(\muteacher-\muref)$
(Appendix~\ref{app:derivation}). We regress the student's transition mean
onto this target and calibrate a separate budget for each teacher.
When the targets conflict, the per-step weights determine how the loss
trades off their residuals (Sec.~\ref{sec:muv}).
Section~\ref{sec:frontier} compares training with weight-space scaling
and inference-time field extrapolation.

\subsection{Closed Form of the Extrapolated Target}
\label{app:derivation}
The main paper states that the extrapolated target of
Eq.~\eqref{eq:care-target} is exact rather than heuristic, the mean of a
distribution available in closed form, and that the transition variance
never enters it (Sec.~\ref{sec:care}). This section derives both statements.

\subsubsection{Reward Scaling Tilts the Aligned Distribution.}
Each teacher is the product of KL-anchored reward alignment started from the
frozen reference. At the level of a single sampling transition (we suppress
the state and step index; every statement here is per state and per step),
such a run solves
\begin{equation}
\max_{p}\;\mathbb{E}_{p}[r]-\beta\,
\mathrm{KL}\!\left(p\,\Vert\,p_{\mathrm{ref}}\right),
\label{eq:align}
\end{equation}
whose maximizer is the Gibbs distribution
$p_m\propto p_{\mathrm{ref}}\,e^{r/\beta}$. Read backwards, the teacher
carries what its run bought as an implicit reward,
$r/\beta=\log(p_m/p_{\mathrm{ref}})+\mathrm{const}$ \citep{yang2026learning}.
Scaling the reward while keeping the anchor, i.e., solving
Eq.~\eqref{eq:align} with $\lambda r$ in place of $r$, therefore has maximizer
\begin{equation}
p_{\lambda}\propto p_{\mathrm{ref}}\,e^{\lambda r/\beta}
=p_{\mathrm{ref}}\Bigl(\tfrac{p_m}{p_{\mathrm{ref}}}\Bigr)^{\!\lambda}
=p_{\mathrm{ref}}^{\,1-\lambda}\,p_m^{\lambda},
\label{eq:tilt}
\end{equation}
the geometric tilt quoted in App.~\ref{app:related}, and the precise sense in
which training toward the extrapolated target rescales the reward-to-anchor
ratio the teacher was trained under (Sec.~\ref{sec:care}): $\lambda$ multiplies $r$
against the same $\beta$. For the sequence-level objective of \citet{yang2026learning}, the normalizer in Eq.~\eqref{eq:tilt} sums over
all sequences and is intractable. For each Gaussian transition in flow
matching, we can evaluate the tilt in closed form.

\subsubsection{The Gaussian Tilt Closes in Four Lines.}
A transition of the stochastic sampler is Gaussian with a variance set by the
schedule rather than predicted by the network, and the teachers are LoRA
adapters on the same frozen backbone, so the reference and a teacher share
that variance and differ only in the mean:
$p_{\mathrm{ref}}=\mathcal{N}(\muref,\sigma^{2}I)$
and $p_{m}=\mathcal{N}(\muteacher,\sigma^{2}I)$. Substituting into
Eq.~\eqref{eq:tilt} gives the exponent
$-\bigl[(1-\lambda)\lVert z-\muref\rVert^{2}+\lambda\lVert
z-\muteacher\rVert^{2}\bigr]/(2\sigma^{2})$, and because the two quadratic
coefficients sum to $(1-\lambda)+\lambda=1$, the bracket re-completes to a
single square,
\begin{align}
&(1-\lambda)\lVert z-\muref\rVert^{2}
+\lambda\lVert z-\muteacher\rVert^{2}\nonumber\\
&\quad=\bigl\lVert z-\muref-\lambda(\muteacher-\muref)\bigr\rVert^{2}
+\mathrm{const},
\label{eq:square}
\end{align}
so that
$p_{\lambda}=\mathcal{N}\bigl(\muref+\lambda(\muteacher-\muref),\,\sigma^{2}I\bigr)$:
the tilt of a Gaussian transition is again a Gaussian transition, and its mean
is exactly the target of Eq.~\eqref{eq:care-target}. Like the per-step
definition of $\tilde{\mu}_{m,j}$ itself, this statement is about each
sampling transition, the same level at which classifier-free guidance
operates \citep{ho2022classifier}. Three remarks complete the picture.
First, the shared variance $\sigma^2$ cancels from the expression for the
extrapolated mean at each step (Sec.~\ref{sec:care}). For positive shared
variance, the reverse KL between Gaussian transitions weights the squared
mean error by the inverse variance, up to a constant factor
(Table~\ref{tab:weights}). With deterministic Euler rollouts, we retain
the same mean target and minimize the squared mean error directly,
as in Eq.~\eqref{eq:opd} with the teacher mean replaced by
Eq.~\eqref{eq:care-target}. Second, the unit
quadratic coefficient also means $p_{\lambda}$ stays a proper (normalizable)
Gaussian for every $\lambda$, including $\lambda>1$ where the factor
$p_{\mathrm{ref}}^{\,1-\lambda}$ alone would diverge; extrapolation is
therefore as well-posed as interpolation. Third, $\lambda=1$ gives
$p_{\lambda}=p_{m}$, the sense in which \method{} recovers DiffusionOPD
exactly, and applying the tilt independently in each teacher slot with its own
budget yields Eq.~\eqref{eq:care-target} verbatim.

The derivation idealizes the teacher: the identification of
$\log(p_m/p_{\mathrm{ref}})$ with the trained reward is exact when the
teacher solves Eq.~\eqref{eq:align} exactly, whereas the actual teachers are
finite-step LoRA products of separate RL runs and satisfy it only
approximately, to degrees that differ across tasks (the saturation asymmetry
of Sec.~\ref{sec:results}). The closed form therefore fixes the
functional form of the target, affine in the teacher--reference difference
with no variance dependence, while the value of each $\lambda_m$ absorbs
what the idealization does not capture and is set by a short trained sweep.
This division of labor is the theoretical counterpart of the empirical
finding that zero-training probes only bound the search while trained sweeps
set the values (Sec.~\ref{sec:frontier}).

\subsection{Efficiency Accounting}
\label{app:eff}
Table~\ref{tab:eff} gives the full dense vs.\ single-point accounting summarized
in Sec.~\ref{sec:efficiency}. The two arms share the calibrated budgets, the
batch size ($36$ rollouts per update), and the hardware (App.~\ref{app:compute}). The forward-equivalent count is analytic: a supervised rollout costs $20+10q$
transformer forward-equivalents, where $20$ is the CFG rollout ($10$ sampling
steps, a CFG call counting as two forwards) and each of the $q$ supervised
steps adds $10$ --- the frozen teacher and reference CFG queries ($4$), the
student's trainable CFG forward ($2$), and its backward ($4$, twice the
forward). Dense supervises $q{=}K{=}9$ steps ($110$ per rollout); single-point
supervises $q{=}1$ ($30$), and its prefix variant stops the rollout at the
query step, costing $2\,\mathbb{E}[j^{*}{+}1]+10=20$ in expectation. We compute ESS and the rate ratio from the measured correlations
(Table~\ref{tab:rho}) and costs using Eqs.~\eqref{eq:ess} and~\eqref{eq:rate-ratio}. The time-to-quality row reports the
first full-set evaluation on each run's checkpoint grid measuring at or above
the threshold (dense step $361$, single-point step $333$); GenEval fluctuates by
several tenths of a point between adjacent checkpoints, so first crossings, not
sustained ones, are reported. The bottom block is the endpoint parity that
Sec.~\ref{sec:efficiency} reads as evidence that supervision density does not
set the quality ceiling.

\begin{table}[ht]
\centering
\small
\setlength{\tabcolsep}{2.2pt}%
\begin{tabular}{lcc}
\toprule
 & dense & single-point \\
\midrule
wall-clock per update & $19.7$\,s & $6.4$\,s \\
fwd-equiv / rollout & $110$ & $30$ \\
supervision pairs / update & $324$ & $36$ \\
updates / hour & $183$ & $563$ \\
independent rollouts / hour & $6.6$k & $20.3$k \\
supervision pairs / hour & $59$k & $20$k \\
bundle ESS (Eq.~\eqref{eq:ess}) & $2.8$--$4.1$ & $1$ (indep.) \\
rate ratio $r(\hat\rho)$ (Eq.~\eqref{eq:rate-ratio}) & \multicolumn{2}{c}{$0.76$--$1.10$} \\
time to GenEval $96.5$ & $1.98$\,h & $0.59$\,h \\
prefix rollout (optional) & --- & $\times1.45$ updates \\
\midrule
endpoint Pick/OCR/Gen & $23.70/95.1/97.0$ & $23.68/95.0/97.2$ \\
\bottomrule
\end{tabular}
\caption{Efficiency accounting, dense vs.\ single-point at the calibrated budgets (batch $36$ rollouts/update).}
\label{tab:eff}
\end{table}

\subsection{Query-Step Distribution}
\label{app:qpos}
Table~\ref{tab:qpos} reports the ablation summarized in Sec.~\ref{sec:ablations}:
the shared-uniform default against a per-sample uniform arm (same marginal,
mixed batches) and three per-sample Beta-biased arms --- low noise
(Beta$(5,2)$, the DanceOPD prior), the middle (Beta$(5,5)$), and high noise
(Beta$(2,5)$). All arms use the calibrated $\lambda$s and the $\mu$ objective,
and are judged against the default at checkpoints $331$ (mid-training) and
$751$ (end of training) by the paired test of Sec.~\ref{sec:ablations}.

\begin{table}[ht]
\centering
\scriptsize
\setlength{\tabcolsep}{1.6pt}%
\begin{tabular}{lcccc}
\toprule
$j^{*}$ scheme & Pick & OCR & GenEval & $t$ (P/O/G) \\
 & \multicolumn{3}{c}{\scriptsize checkpoint $331\,/\,751$} & \\
\midrule
shared uniform (default) & 23.66/\textbf{23.68} & 94.0/\textbf{95.0} & 97.0/\textbf{97.2} & --- \\
\midrule
\multicolumn{5}{l}{\emph{per-sample draws:}}\\
\quad uniform    & 23.59/23.67 & 94.3/93.9 & 95.6/96.1 & $-1.3/\mathbf{-2.2}/\mathbf{-5.6}$ \\
\quad low-noise  & 23.59/23.66 & 94.5/94.4 & 91.8/93.3 & $\mathbf{-2.6}/-1.1/\mathbf{-20.4}$ \\
\quad mid        & 23.62/23.66 & 94.4/94.8 & 94.8/96.5 & $-1.9/-0.4/\mathbf{-8.1}$ \\
\quad high-noise & 23.54/23.60 & 94.0/94.5 & 95.3/96.8 & $\mathbf{-8.4}/-0.9/\mathbf{-5.0}$ \\
\bottomrule
\end{tabular}
\caption{Query-step distribution ablation (cells at checkpoint $331/751$). Bold in the score columns marks the best value at the final checkpoint; bold $t$ values mark $|t|\ge 2$.}
\label{tab:qpos}
\end{table}

\subsection{Measuring the Within-Trajectory Gradient Correlation}
\label{app:rho}
The estimand is the pairwise correlation $\rho$ entering
Eqs.~\eqref{eq:bundle-var}--\eqref{eq:rate-ratio}: for two supervised steps
$i{\neq}j$ of the \emph{same} rollout, the correlation of their loss gradients'
\emph{deviation} components. Decompose the per-step gradient as
\begin{equation}
g(m,j)=\bar g+a_j+\varepsilon_{m,j},
\label{eq:grad-decomp}
\end{equation}
where $\bar g$ is the grand mean over rollouts $m$ and steps $j$ (the shared
``true-gradient'' component that every sample carries by design), $a_j$ is a
step-specific mean offset ($\sum_j a_j=0$), and $\varepsilon$ is rollout-specific
noise. Only the deviation $g-\bar g$ is relevant to bundle variance ---
\emph{centering is essential}: uncentered cosines would count the shared $\bar g$
in every pair and systematically inflate $\hat\rho$.

\paragraph{Protocol.} At a frozen student checkpoint (we use steps $331$ and $61$
of the single-point pt2 run), for each teacher slot we roll out $M{=}24$
trajectories and compute all $K{=}9$ per-step LoRA gradients of the CARE loss
($1.9\times10^{7}$ parameters). Gradients are projected onto a fixed random set of
$2^{20}$ coordinates (Johnson--Lindenstrauss: cosine distortion
${\sim}10^{-3}$), centered by the per-teacher grand mean, and normalized;
$\hat\rho_{\mathrm{within}}$ averages the $\binom{9}{2}$ within-rollout cosine
pairs over rollouts, and $\hat\rho_{\mathrm{between}}$ (same step, different
rollouts) reads off the step-specific share $\lVert a_j\rVert^2$. Sampling error
at $M{=}24$ is $\pm0.02$--$0.03$; Table~\ref{tab:rho} reports the
per-teacher values. Two properties make the equicorrelation formula
exact rather than approximate: a dense bundle covers every $j$ exactly once, so
the $a_j$ cancel within a bundle ($\sum_j a_j=0$), and this cancellation is
automatically absorbed by the centered $\hat\rho_{\mathrm{within}}$ --- one can
verify $(1-\rho_{\mathrm{b}})\bigl(1+(K{-}1)\rho_\varepsilon\bigr)=
1+(K{-}1)\rho_{\mathrm{w}}$ identically.

\begin{table}[ht]
\centering
\small
\begin{tabular}{lccccc}
\toprule
teacher & $\hat\rho_{\mathrm{w}}^{@61}$ & $\hat\rho_{\mathrm{w}}^{@331}$ &
$\hat\rho_{\mathrm{b}}^{@331}$ & ESS$(9)$ & $r(\hat\rho)$ \\
\midrule
preference & 0.260 & 0.187 & 0.265 & 3.61 & 0.85 \\
OCR        & 0.206 & 0.275 & 0.312 & 2.81 & 1.10 \\
GenEval    & 0.155 & 0.151 & 0.214 & 4.07 & 0.76 \\
\bottomrule
\end{tabular}
\caption{Measured gradient correlations per teacher slot. $\hat\rho_{\mathrm{w}}$: within-trajectory (the $\rho$ of Eq.~\eqref{eq:bundle-var}), at checkpoints $61/331$; $\hat\rho_{\mathrm{b}}$: same-step cross-rollout; ESS and $r$ at checkpoint 331.}
\label{tab:rho}
\end{table}

\subsection{Zero-Training Extrapolation Landscapes}
\label{app:landscapes}
This section collects the zero-training extrapolation measurements referenced
in Sec.~\ref{sec:frontier}. Table~\ref{tab:frontier-arms} gives the
head-to-head arms at matched budgets: training-free field extrapolation
against the trained student. Table~\ref{tab:frontier} is the three-level
ladder, comparing one extrapolation direction under one protocol at three
commitment levels: weight-space scaling, function-space (inference-time)
extrapolation, and the trained student.
The field numbers in Table~\ref{tab:frontier} use oracle task routing (each
task scored under its own teacher's field at that task's own best $\lambda$),
which is every advantage we can grant an inference-time system; the trained column
is the single multi-teacher student, which makes its wins conservative. The
reading matches Sec.~\ref{sec:frontier}: weight-space scaling collapses first,
raw-field integration compounds off-manifold error and saturates at modest
$\lambda$, and only training extends the usable range to $\lambda{=}3$. The
reverse control of Sec.~\ref{sec:frontier}, training \emph{at} the
weight-space optima $\lambda{=}(1,2,1.25)$, is the argmax arm of
Table~\ref{tab:ofat-full}.

\providecommand{\frontierrows}{}
\renewcommand{\frontierrows}{%
field extrapolation (no training) & 21.92 & 84.0 & 90.4 \\
\method{} (trained) & 23.70 & 95.1 & 97.0 \\
}

\begin{table}[ht]
\centering
\footnotesize
\setlength{\tabcolsep}{3.4pt}%
\begin{tabular}{lccc}
\toprule
 & Pick & OCR & GenEval \\
\midrule
\frontierrows
\midrule
teachers (own task) & 23.70 & 93.8 & 95.1 \\
SD3.5-M base        & 21.79 & 55.5 & 64.3 \\
\bottomrule
\end{tabular}
\caption{Skipping training versus training at identical budgets $(1.25,2,2)$ (identical rewards and task distribution, no oracle routing): the training-free field extrapolation is uniformly worse. Summarized in Sec.~\ref{sec:frontier}.}
\label{tab:frontier-arms}
\end{table}

\begin{table}[t]
\centering
\small
\setlength{\tabcolsep}{2.6pt}%
\begin{tabular}{lccccc}
\toprule
& \multicolumn{2}{c}{naive (weight)} & \multicolumn{2}{c}{field (inference)} & trained \\
\cmidrule(lr){2-3}\cmidrule(lr){4-5}\cmidrule(lr){6-6}
reward & peak & @$3$ & peak & @$3$ & pt3 \\
\midrule
Pick    & 24.04\,{\scriptsize($1.0$)}  & 17.77 & 24.07\,{\scriptsize($1.25$)} & 23.27 & 24.07 \\
OCR     & 97.4\,{\scriptsize($2$)}    & 68.6 & 98.5\,{\scriptsize($1.25$)} & 97.9 & \textbf{98.8} \\
GenEval & 92.9\,{\scriptsize($1.25$)} & 23.3 & 93.9\,{\scriptsize($1.5$)}  & 88.7 & \textbf{93.9} \\
\bottomrule
\end{tabular}
\caption{One extrapolation direction at three commitment levels, one protocol (probe prompts $n{=}32/48/48$; OCR and GenEval $\times100$, Pick on the main-paper scale, raw $\times26$; peak = best value, its $\alpha/\lambda$ in parentheses). naive$\to$field replaces weight-space scaling with function-space extrapolation; field$\to$trained adds the training-time manifold projection of Sec.~\ref{sec:frontier}. The trained column is the multi-teacher student at $\lambda{=}(1.25,3,3)$ (pt3 of Appendix~\ref{app:grid}). Probe-subset values are not directly comparable to the full-set tables.}
\label{tab:frontier}
\end{table}

\subsection{The Extrapolation Vector: OFAT and the Full Grid}
\label{app:grid}
\begin{figure*}[t]
\centering
\includegraphics[width=0.94\textwidth]{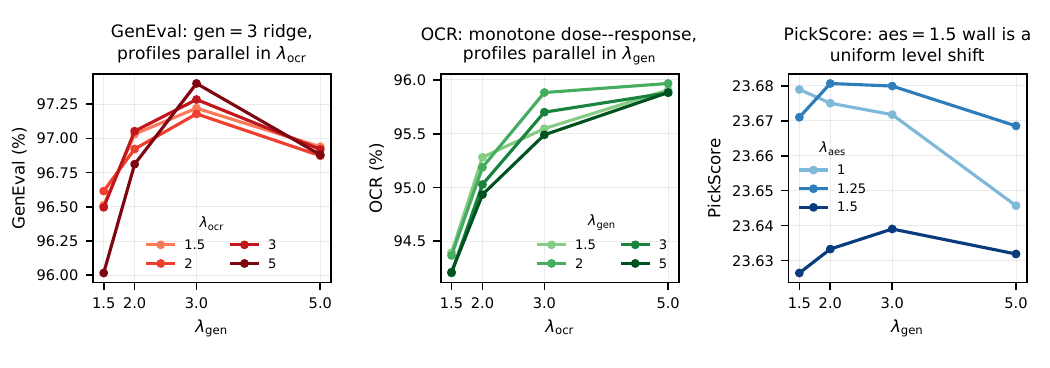}
\caption{Interaction profiles from the $\lambda$ grid (cell = mean of checkpoints 691/751; each panel averages over the factor not shown). Parallel profiles indicate non-interacting budgets; the three act near-independently, so calibration decomposes per teacher rather than requiring a joint search.}
\label{fig:grid-int}
\end{figure*}

We probe the $\lambda$ response at two scales. First, one-factor-at-a-time moves
around the balanced operating point pt2 $=(1.25,2,2)$ (order:
preference/OCR/GenEval) with the joint corners pt3/pt4 (Table~\ref{tab:ofat});
then a full trained grid over
$\lambda_{\mathrm{aes}}\in\{1,1.25,1.5\}$,
$\lambda_{\mathrm{ocr}},\lambda_{\mathrm{gen}}\in\{1.5,2,3,5\}$ ($48$ cells,
$39$ newly trained plus the anchors; two checkpoints each; interaction
structure in Fig.~\ref{fig:grid-int}, full surface heatmaps and numbers in
Fig.~\ref{fig:grid} and Tables~\ref{tab:grid-full-751}
and~\ref{tab:grid-full-691} below). Five findings. \emph{(i) Extrapolation helps everywhere}: every grid cell exceeds the
$\lambda{=}1$ origin on GenEval ($\geq 95.9$ vs.\ $95.5$): the direction is
robust, only the budget needs tuning. \emph{(ii) The GenEval budget is a main
effect that single comparisons cannot resolve.} Any individual gen $2{\to}3$
move sits within noise ($|t|<1.5$, signs flipping across checkpoints), but
pooling the move over the grid's twelve (aes,\,ocr) configurations,
checkpoints averaged, gives $+0.32\pm0.10$pp ($t{=}{+}3.1$), a consistent ridge
along the gen$=3$ column ($97.0$--$97.5$ across the aes$\leq 1.25$ planes) that
recedes at gen$=5$
(Fig.~\ref{fig:grid-int}, left). The OFAT comparison alone
would attribute pt3's gain over pt2 ($+0.61\pm0.31$pp, $t{=}1.95$) to an
ocr$\times$gen interaction; the grid overturns this: the gen main effect
suffices, and no interaction is required ($(1.25,1.5,3)$ already reaches
$97.4$). \emph{(iii) OCR follows a monotone dose--response} along
$\lambda=1{\to}1.5{\to}2{\to}3{\to}5$ ($93.3{\to}94.4{\to}95.1{\to}95.5{\to}95.9$
at checkpoint $751$: the origin, then the
$\lambda_{\mathrm{ocr}}{=}\lambda_{\mathrm{gen}}$ cells of the aes$=$1.25
plane), largely independent of the other budgets across the grid; at
gen$=3$ it keeps paying to $\lambda_{\mathrm{ocr}}{=}5$, giving the grid
frontier $(1.25,5,3)$ of Tables~\ref{tab:grid-full-751}
and~\ref{tab:grid-full-691}. \emph{(iv) The preference budget
boundary is sharp, two-sided, and plane-wide}: raising the preference slot
$1.25{\to}1.5$ buys real Aesthetic/HPSv2 gains ($+0.05$/$+0.14$) at a real
PickScore cost ($-0.05$ raw, paired $t{=}{-}6.0/{-}7.1$), and the grid confirms
the wall cell by cell: on same-(ocr,\,gen) cells (mean of checkpoints
$691/751$), the aes$=1.5$ cell sits strictly below both its aes$=1$ and
aes$=1.25$ counterparts in $15$ of $16$ settings, the single exception a tie at
$(5,5)$. This is a preference-\emph{internal} trade, expected from the aesthetics teacher's
three-reward mixture training (Setup): pushing $\lambda_{\mathrm{aes}}$ shifts
the mixture's internal balance, and we resolve it on the primary readout,
keeping $1.25$. \emph{(v) The weight-space optima do not transfer.}
Training at the weight-space optima $\lambda{=}(1,2,1.25)$
(the argmax arm of Table~\ref{tab:ofat-full}) never beats the calibrated
center on any primary readout and is consistently worse on HPSv2 and GenEval
at both checkpoints (HPS $-0.32/{-0.36}$, GenEval $-0.6/{-0.6}$): trained
extrapolation, not the zero-training landscape, sets the usable budget.

\begin{table}[t]
\centering
\scriptsize
\setlength{\tabcolsep}{2.2pt}%
\begin{tabular}{lccccc}
\toprule
$\lambda$ (pref,ocr,gen) & Pick & Aes & HPS & OCR & GenEval \\
 & \multicolumn{5}{c}{\scriptsize checkpoint $691\,/\,751$} \\
\midrule
pt2 $(1.25,2,2)$   & 23.69/23.70 & 6.70/6.72 & 37.1/37.2 & 95.3/95.1 & 96.8/97.0 \\
\midrule
g15 $(1.25,2,1.5)$ & 23.68/23.68 & 6.71/6.72 & 37.1/37.1 & 95.3/94.6 & 96.4/97.0 \\
g30 $(1.25,2,3)$   & 23.70/23.69 & 6.71/6.71 & 37.1/37.1 & 95.2/95.4 & 97.1/97.1 \\
o30 $(1.25,3,2)$   & 23.68/23.68 & 6.71/6.71 & 37.1/37.1 & 95.7/95.4 & 96.6/97.2 \\
a15 $(1.5,2,2)$    & \textbf{23.63/23.65} & \textbf{6.75/6.76} & \textbf{37.3/37.3} & 95.1/95.3 & 96.7/96.5 \\
\midrule
pt3 $(1.25,3,3)$   & 23.68/23.66 & 6.71/6.70 & 37.1/37.1 & 95.5/95.5 & \textbf{97.4/97.6} \\
pt4 $(1.25,5,5)$   & 23.65/23.66 & 6.72/6.72 & 37.0/36.9 & \textbf{95.5/95.9} & 96.9/97.1 \\
\bottomrule
\end{tabular}
\caption{One-factor-at-a-time ablation of the extrapolation vector around pt2 (dense, full test sets, checkpoint $691/751$). Bold marks differences from pt2 that survive the paired test.}
\label{tab:ofat}
\end{table}

\subsection{Training Curves}
\label{app:curves}
\label{app:nft}

\begin{figure*}[p]
\centering
\includegraphics[width=0.49\textwidth]{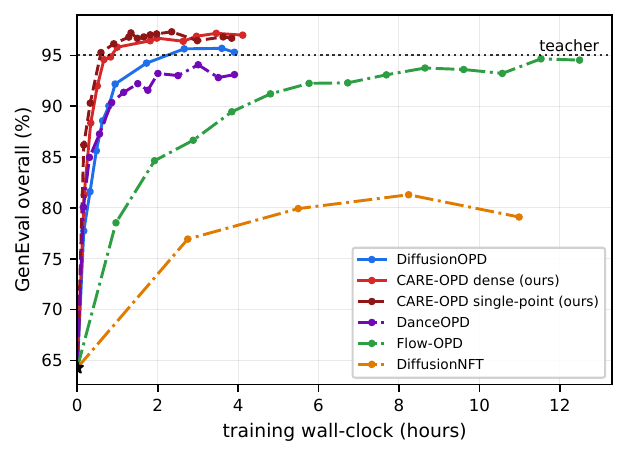}\\
{\scriptsize (a)}\\[2pt]
\includegraphics[width=0.49\textwidth]{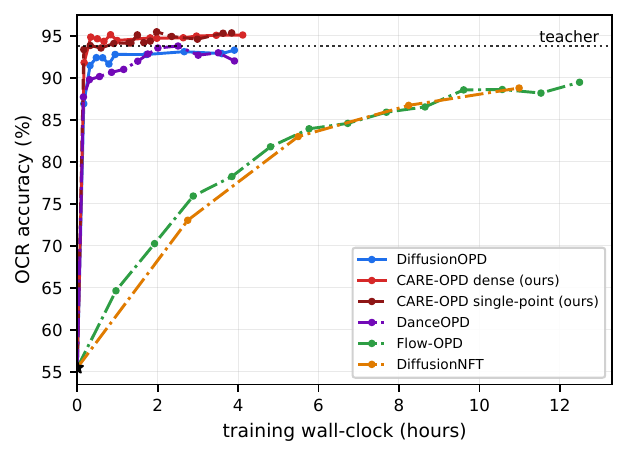}\\
{\scriptsize (b)}\\[2pt]
\includegraphics[width=0.49\textwidth]{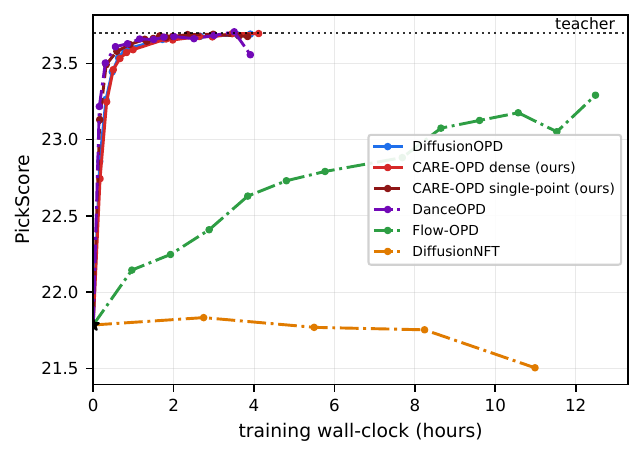}\\
{\scriptsize (c)}
\caption{Quality--time curves on the full official prompt sets: (a) GenEval,
(b) OCR, (c) PickScore. All runs start from the same base model (star) and
the dotted line marks each task's teacher. Every OPD curve is drawn to the
end of its training run; the Flow-OPD long run saturates below the teacher
level by $12$ hours, and DiffusionNFT, joint multi-reward RL over the same
three rewards \citep{diffusionnft}, climbs far below every distillation
method on the structured tasks while its PickScore never leaves the base
level.}
\label{fig:curves}
\end{figure*}

Figure~\ref{fig:curves} gives the GenEval quality--time comparison referred to
throughout the main text, with panels (b) and (c) the OCR and PickScore
companions under the identical
protocol (same runs, the full official prompt sets, wall-clock measured from
checkpoint timestamps). The readings mirror the main text. Calibrated
extrapolation lifts GenEval and OCR above the teacher regardless of
supervision density, and single-point traces the dense trajectories at a third
of the per-update cost. The Flow-OPD baseline rises an order of magnitude more
slowly on every metric, saturating just below the teacher level within the
window (its $23$-hour converged endpoint is the Flow-OPD row of
Table~\ref{tab:main-full}). DiffusionNFT, the joint multi-reward RL paradigm,
is slower still and lopsided: after $11$ hours it sits at $79$ GenEval and
$89$ OCR while PickScore never leaves the base level, the reward seesaw
that motivates decoupling in the first place; its full $94$-hour trajectory is
tabulated in Table~\ref{tab:main-full}. PickScore tells
a subtler story among the OPD systems. All CARE-OPD variants converge to the
baseline's preference level (the calibrated
$\lambda_{\mathrm{pref}}{=}1.25$ at work). The DanceOPD baseline is the
\emph{fastest early riser} on preference (its Beta$(5,2)$ low-noise-biased
queries concentrate supervision precisely on the appearance-dominant steps),
but the head start does not last: on the full test sets its PickScore saturates at
$23.56$--$23.61$, below every CARE-OPD variant ($23.66$--$23.70$), while its
structured metrics never close the gap. The same low-noise emphasis that buys the
early preference gains is what starves layout and text rendering; the query-step
ablation isolates exactly this bias at a fixed objective ($-3.9$ to $-5.2$pp
GenEval). This is a trajectory-level illustration of the step-role picture of
Sec.~\ref{sec:muv}.

\subsection{Full Metric Tables}
\label{app:full-tables}
\begin{figure*}[t]
\centering
\includegraphics[width=0.94\textwidth]{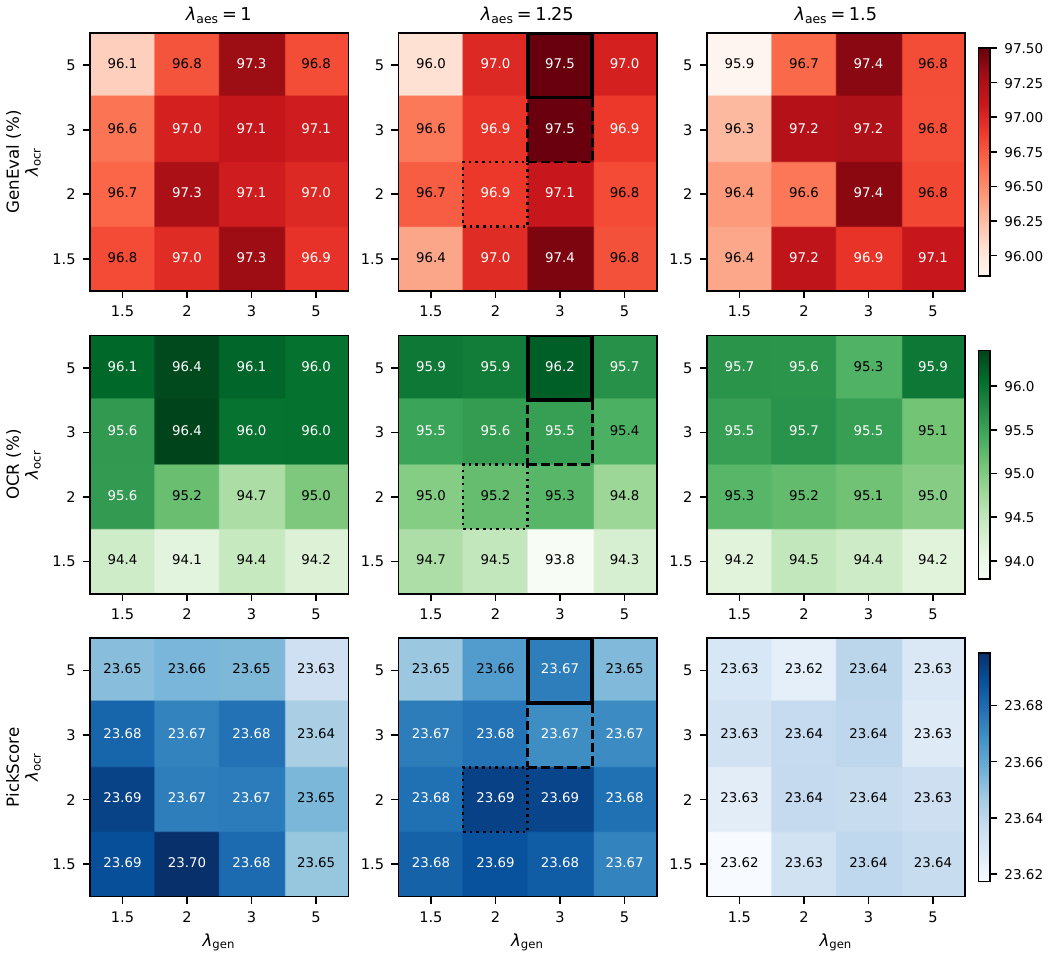}
\caption{Full $\lambda$-grid response surface (mean of checkpoints 691/751; color scale shared within each row so the three planes are comparable). Boxes on the middle column mark pt2, pt3, and the grid frontier $(1.25,5,3)$; cell $(1.5,1.5,1.5)$ is evaluated at checkpoint 691 only.}
\label{fig:grid}
\end{figure*}

Every model in this study is evaluated on the full seven-metric suite (PickScore,
ClipScore, HPSv2.1, Aesthetic, ImageReward, OCR, GenEval) at every reported
checkpoint; main-text tables show the metrics relevant to each argument. This
section provides the complete records: the matched-step and matched-wall-clock
comparisons promised by Table~\ref{tab:main} of the main paper, together with the
global-$\lambda$ arms and the DiffusionNFT trajectory
(Table~\ref{tab:main-full}); the
objective-form comparison over all metrics and both checkpoints, including
independent re-runs and one single-teacher control per teacher
(Table~\ref{tab:muv-full}); the query-step ablation likewise
(Table~\ref{tab:qpos-full}); the extrapolation-vector ablation likewise
(Table~\ref{tab:ofat-full}); and the full $\lambda$-grid response surface at
both checkpoints, as per-plane heatmaps (Fig.~\ref{fig:grid}) and numerically
(Tables~\ref{tab:grid-full-751} and~\ref{tab:grid-full-691}).

\begin{table*}[t]
\centering
\small
\setlength{\tabcolsep}{4.5pt}%
\begin{tabular}{lccccccc}
\toprule
Model & Pick & Clip & HPS & Aes & ImgRwd & OCR & Gen \\
\midrule
SD3.5-M base & 21.79 & 28.82 & 29.65 & 5.97 & 1.05 & 55.5 & 64.3 \\
\method{} dense, @751 ($4.1$h) & 23.70 & 30.50 & 37.16 & 6.72 & 1.61 & 95.1 & 97.0 \\
\method{} single-point, @750 ($1.3$h, matched steps) & 23.68 & 30.51 & 37.07 & 6.71 & 1.60 & 95.0 & 97.2 \\
\quad single-point $\lambda{=}(1.25,2,2)$, @2161 ($3.8$h, matched wall-clock) & 23.68 & 30.45 & 37.11 & 6.72 & 1.59 & 95.3 & 96.7 \\
\quad single-point $\lambda{=}(1.25,3,3)$, @2461 ($3.8$h, matched wall-clock) & 23.68 & 30.47 & 37.01 & 6.71 & 1.59 & 95.9 & 97.2 \\
\midrule
\multicolumn{8}{l}{\emph{global-$\lambda$ arms (one shared budget for all teachers; per-teacher configurations in Tables~\ref{tab:ofat-full}--\ref{tab:grid-full-691}):}}\\
global $\lambda{=}1.25$, @781 & 23.67 & 30.47 & 37.14 & 6.72 & 1.60 & 94.1 & 96.1 \\
global $\lambda{=}1.5$, @691  & 23.62 & 30.38 & 37.29 & 6.76 & 1.60 & 94.2 & 96.4 \\
global $\lambda{=}2$, @721    & 23.46 & 29.97 & 37.16 & 6.81 & 1.56 & 94.8 & 96.6 \\
\midrule
\multicolumn{8}{l}{\emph{external baselines at matched budgets:}}\\
DanceOPD, @751 ($1.25$h) & 23.61 & 30.56 & 36.43 & 6.62 & 1.59 & 92.3 & 92.2 \\
DanceOPD, @2341 ($3.9$h) & 23.56 & 30.54 & 36.57 & 6.63 & 1.59 & 92.0 & 93.1 \\
Flow-OPD, @240 ($3.8$h)$^{\dagger}$ & 22.63 & 29.21 & 32.33 & 6.42 & 1.30 & 78.2 & 89.5 \\
Flow-OPD, @300 ($4.8$h)$^{\dagger}$ & 22.73 & 29.35 & 32.52 & 6.48 & 1.33 & 81.8 & 91.2 \\
Flow-OPD, @720 ($11.5$h) & 23.05 & 29.79 & 33.83 & 6.48 & 1.47 & 88.2 & 94.7 \\
Flow-OPD, @1440 ($23.1$h, converged) & 23.44 & 30.17 & 35.46 & 6.58 & 1.54 & 90.3 & 94.7 \\
\midrule
\multicolumn{8}{l}{\emph{DiffusionNFT (joint multi-reward RL over the same three rewards):}}\\
DiffusionNFT, @30 ($2.9$h)   & 21.83 & 28.31 & 31.93 & 6.13 & 1.28 & 73.0 & 76.9 \\
DiffusionNFT, @60 ($5.7$h)   & 21.77 & 28.20 & 31.90 & 6.14 & 1.28 & 83.0 & 79.9 \\
DiffusionNFT, @120 ($11.4$h) & 21.50 & 28.16 & 31.36 & 6.06 & 1.24 & 88.8 & 79.1 \\
DiffusionNFT, @240 ($22.8$h) & 21.76 & 28.40 & 32.02 & 6.12 & 1.30 & 92.4 & 84.5 \\
DiffusionNFT, @510 ($48.5$h) & 21.68 & 28.10 & 31.48 & 6.10 & 1.26 & 92.5 & 88.9 \\
DiffusionNFT, @750 ($71.3$h) & 21.90 & 28.55 & 32.05 & 6.13 & 1.35 & 92.9 & 92.1 \\
DiffusionNFT, @990 ($94.1$h, final) & 21.84 & 28.63 & 31.75 & 6.08 & 1.35 & 96.0 & 92.3 \\
\bottomrule
\end{tabular}
\caption{Matched-budget comparisons, global-$\lambda$ arms, and the
DiffusionNFT trajectory (raw scales, full official prompt sets). Top: the two
\method{} rows of the main paper's Table~\ref{tab:main} and matched-wall-clock single-point
runs at two budget settings --- $3.8$\,h of measured GPU time each (wall-clock
from checkpoint timestamps; the $(1.25,3,3)$ run averaged $5.6$ rather than
$6.4$\,s per update) against the dense run's $4.1$\,h, ${\sim}3\times$ the steps, the
same endpoints within noise. Middle: a single shared budget degrades PickScore
as it grows, the arm that motivates per-teacher budgets. Bottom: external
baselines at matched step and matched wall-clock ($^{\dagger}$not converged at
that budget), and the DiffusionNFT trajectory to $94$ hours --- OCR keeps
climbing while every preference metric decays to or below the base, the
reward seesaw of joint multi-reward RL.}
\label{tab:main-full}
\end{table*}

\begin{table*}[t]
\centering
\small
\begin{tabular}{llccccccc}
\toprule
config & arm & Pick & Clip & HPS & Aes & ImgRwd & OCR & Gen \\
\midrule
pt1 @751 & $\mu$ & 23.67 & 30.57 & 36.82 & 6.64 & 1.60 & 94.9 & 97.2 \\
pt1 @331 & $\mu$ & 23.65 & 30.53 & 36.72 & 6.62 & 1.60 & 94.6 & 96.5 \\
pt1 @751 & $v$ & 23.55 & 30.17 & 36.23 & 6.64 & 1.58 & 94.3 & 95.9 \\
pt1 @331 & $v$ & 23.31 & 29.96 & 35.24 & 6.56 & 1.54 & 93.0 & 93.4 \\
\midrule
pt2 @751 & $\mu$ & 23.68 & 30.51 & 37.07 & 6.71 & 1.60 & 95.0 & 97.2 \\
pt2 @331 & $\mu$ & 23.66 & 30.46 & 37.11 & 6.71 & 1.60 & 94.0 & 97.0 \\
pt2 @751 & $v$ & 23.59 & 30.23 & 36.64 & 6.71 & 1.58 & 94.3 & 96.1 \\
pt2 @331 & $v$ & 23.43 & 29.84 & 36.03 & 6.67 & 1.57 & 93.4 & 93.7 \\
\midrule
pt3 @751 & $\mu$ & 23.67 & 30.46 & 37.08 & 6.71 & 1.60 & 95.5 & 97.3 \\
pt3 @331 & $\mu$ & 23.64 & 30.34 & 36.99 & 6.70 & 1.59 & 95.1 & 97.1 \\
pt3 @751 & $v$ & 23.51 & 30.05 & 36.36 & 6.69 & 1.57 & 94.9 & 96.2 \\
pt3 @331 & $v$ & 23.22 & 29.46 & 35.18 & 6.63 & 1.53 & 93.6 & 94.0 \\
\midrule
\multicolumn{9}{l}{\emph{pt2 step-weight-family cells and independent re-runs:}}\\
pt2 @751 & $w{=}\Delta\sigma^2/\sigma_t^2$ (92\%) & 23.60 & 30.25 & 36.63 & 6.70 & 1.58 & 95.2 & 92.6 \\
pt2 @331 & $w{=}\Delta\sigma^2/\sigma_t^2$ (92\%) & 23.47 & 30.10 & 36.08 & 6.66 & 1.55 & 94.7 & 88.7 \\
pt2 @751 & $w{=}1/\sigma_t^2$ (69\%) & 23.67 & 30.35 & 37.05 & 6.72 & 1.60 & 94.3 & 96.7 \\
pt2 @331 & $w{=}1/\sigma_t^2$ (69\%) & 23.60 & 30.35 & 36.73 & 6.69 & 1.59 & 93.7 & 95.9 \\
pt2 @751 & $\mu$ (repl.) & 23.66 & 30.37 & 37.01 & 6.72 & 1.60 & 94.7 & 96.7 \\
pt2 @331 & $\mu$ (repl.) & 23.60 & 30.26 & 36.72 & 6.69 & 1.59 & 94.1 & 95.6 \\
pt2 @751 & $v$ (repl.) & 23.60 & 30.27 & 36.67 & 6.70 & 1.60 & 95.1 & 95.5 \\
pt2 @331 & $v$ (repl.) & 23.43 & 29.94 & 36.11 & 6.66 & 1.58 & 93.6 & 94.1 \\
\midrule
\multicolumn{9}{l}{\emph{Single-teacher controls at calibrated budgets, evaluated on each teacher's own task}}\\
ocr-teach @751 & $\mu$+MSE & 20.77 & 27.99 & 26.25 & 5.70 & 0.82 & 95.2 & 63.4 \\
ocr-teach @331 & $\mu$+MSE & 20.77 & 27.94 & 26.24 & 5.69 & 0.81 & 95.3 & 62.2 \\
ocr-teach @751 & $v$+MSE & 20.77 & 28.01 & 26.02 & 5.69 & 0.78 & 95.3 & 63.1 \\
ocr-teach @331 & $v$+MSE & 20.75 & 27.96 & 26.14 & 5.68 & 0.79 & 95.5 & 62.2 \\
ocr-teach @751 & $\mu$+KL & 20.78 & 27.94 & 26.22 & 5.70 & 0.82 & 95.1 & 62.8 \\
ocr-teach @331 & $\mu$+KL & 20.78 & 27.87 & 26.23 & 5.69 & 0.81 & 95.0 & 61.4 \\
ocr-teach @751 & $v$+KL & 20.74 & 27.92 & 26.14 & 5.69 & 0.80 & 95.6 & 62.6 \\
ocr-teach @331 & $v$+KL & 20.76 & 27.97 & 26.25 & 5.69 & 0.81 & 95.0 & 61.3 \\
\midrule
aes-teach @751 & $\mu$+MSE & 23.68 & 30.55 & 37.20 & 6.72 & 1.61 & 56.9 & 47.8 \\
aes-teach @331 & $\mu$+MSE & 23.66 & 30.49 & 37.19 & 6.73 & 1.60 & 59.0 & 48.5 \\
aes-teach @751 & $v$+MSE & 23.67 & 30.50 & 37.19 & 6.73 & 1.60 & 57.2 & 44.0 \\
aes-teach @331 & $v$+MSE & 23.66 & 30.48 & 37.12 & 6.72 & 1.60 & 56.1 & 42.4 \\
aes-teach @751 & $\mu$+KL & 23.68 & 30.59 & 37.16 & 6.72 & 1.60 & 56.7 & 48.1 \\
aes-teach @331 & $\mu$+KL & 23.66 & 30.44 & 37.11 & 6.73 & 1.60 & 53.1 & 47.0 \\
aes-teach @751 & $v$+KL & 23.68 & 30.54 & 37.22 & 6.72 & 1.61 & 55.3 & 48.2 \\
aes-teach @331 & $v$+KL & 23.66 & 30.46 & 37.19 & 6.72 & 1.60 & 57.4 & 45.3 \\
\midrule
gen-teach @751 & $\mu$+MSE & 20.80 & 26.11 & 24.74 & 5.59 & 0.48 & 61.0 & 97.3 \\
gen-teach @331 & $\mu$+MSE & 20.78 & 26.04 & 24.45 & 5.60 & 0.45 & 62.2 & 97.1 \\
gen-teach @751 & $v$+MSE & 20.48 & 25.93 & 22.92 & 5.46 & 0.31 & 55.6 & 97.4 \\
gen-teach @331 & $v$+MSE & 20.73 & 26.67 & 23.58 & 5.56 & 0.46 & 61.4 & 97.1 \\
gen-teach @751 & $\mu$+KL & 20.66 & 25.60 & 24.25 & 5.57 & 0.36 & 57.9 & 96.3 \\
gen-teach @331 & $\mu$+KL & 20.79 & 25.92 & 24.17 & 5.60 & 0.41 & 61.2 & 94.0 \\
gen-teach @751 & $v$+KL & 20.73 & 25.46 & 24.77 & 5.59 & 0.42 & 60.9 & 96.9 \\
gen-teach @331 & $v$+KL & 20.80 & 26.01 & 24.60 & 5.60 & 0.45 & 60.5 & 97.0 \\
\bottomrule
\end{tabular}
\caption{Objective-form comparison, full metric suite at both checkpoints (single-point runs; pt1 $=(1,2,2)$, pt2 $=(1.25,2,2)$, pt3 $=(1.25,3,3)$; rows are labeled by the common @331/@751 pair, individual runs save at the nearest step, 333/750 for the $\mu$-arm pt runs). Top: $\mu$- vs.\ $v$-matching across the three $\lambda$ configurations; middle: the two $\sigma_t$-normalized step-weight cells and the independent re-runs of both pt2 arms; bottom: the single-teacher controls, one per teacher at its calibrated budget (OCR at $\lambda{=}2$, aesthetics at $\lambda{=}1.25$, GenEval at $\lambda{=}2$). The percentages in the middle block give the share of total weight assigned to the last two supervised steps (Table~\ref{tab:weights}).
On each teacher's own task all four objective-family members tie at the final checkpoint (OCR $95.1$--$95.6$; PickScore $23.67$--$23.68$; GenEval $96.3$--$97.4$, each spread within twice the run-to-run replicate spread), consistent with the single-teacher results in Sec.~\ref{sec:ablations}; at @331 the KL members are still converging (gen-teach $\mu$+KL $94.0$). Off-task metrics sit near or below the base since each control optimizes a single task.}
\label{tab:muv-full}
\end{table*}
\begin{table*}[t]
\centering
\small
\begin{tabular}{llccccccc}
\toprule
$j^{*}$ scheme & ckpt & Pick & Clip & HPS & Aes & ImgRwd & OCR & Gen \\
\midrule
shared uniform (default) & @331 & 23.66 & 30.46 & 37.11 & 6.71 & 1.60 & 94.0 & 97.0 \\
shared uniform (default) & @751 & 23.68 & 30.51 & 37.07 & 6.71 & 1.60 & 95.0 & 97.2 \\
per-sample uniform & @331 & 23.590 & 30.242 & 36.711 & 6.707 & 1.592 & 94.3 & 95.6 \\
per-sample uniform & @751 & 23.67 & 30.37 & 37.05 & 6.72 & 1.60 & 93.9 & 96.1 \\
per-sample low-noise & @331 & 23.595 & 30.239 & 36.707 & 6.714 & 1.588 & 94.5 & 91.8 \\
per-sample low-noise & @751 & 23.66 & 30.43 & 36.96 & 6.71 & 1.61 & 94.4 & 93.3 \\
per-sample mid & @331 & 23.62 & 30.35 & 36.76 & 6.68 & 1.60 & 94.4 & 94.8 \\
per-sample mid & @751 & 23.66 & 30.35 & 37.04 & 6.72 & 1.60 & 94.8 & 96.5 \\
per-sample high-noise & @331 & 23.54 & 30.26 & 36.55 & 6.65 & 1.60 & 94.0 & 95.3 \\
per-sample high-noise & @751 & 23.60 & 30.45 & 36.86 & 6.69 & 1.60 & 94.5 & 96.8 \\
\bottomrule
\end{tabular}
\caption{Query-step distribution ablation, full metric suite at both checkpoints (summary with paired $t$ in Table~\ref{tab:qpos}); the two @331 rows whose preference metrics coincide at two decimals are printed at three.}
\label{tab:qpos-full}
\end{table*}
\begin{table*}[t]
\centering
\small
\begin{tabular}{llccccccc}
\toprule
$\lambda$ (pref,ocr,gen) & ckpt & Pick & Clip & HPS & Aes & ImgRwd & OCR & Gen \\
\midrule
pt2 $(1.25,2,2)$ & @691 & 23.69 & 30.54 & 37.14 & 6.70 & 1.61 & 95.3 & 96.8 \\
pt2 $(1.25,2,2)$ & @751 & 23.70 & 30.50 & 37.16 & 6.72 & 1.61 & 95.1 & 97.0 \\
g15 $(1.25,2,1.5)$ & @691 & 23.68 & 30.50 & 37.12 & 6.71 & 1.60 & 95.3 & 96.4 \\
g15 $(1.25,2,1.5)$ & @751 & 23.68 & 30.44 & 37.10 & 6.72 & 1.61 & 94.6 & 97.0 \\
g30 $(1.25,2,3)$ & @691 & 23.70 & 30.52 & 37.11 & 6.71 & 1.60 & 95.2 & 97.1 \\
g30 $(1.25,2,3)$ & @751 & 23.69 & 30.45 & 37.09 & 6.71 & 1.60 & 95.3 & 97.1 \\
o30 $(1.25,3,2)$ & @691 & 23.68 & 30.48 & 37.10 & 6.71 & 1.60 & 95.7 & 96.6 \\
o30 $(1.25,3,2)$ & @751 & 23.68 & 30.45 & 37.10 & 6.71 & 1.61 & 95.4 & 97.2 \\
a15 $(1.5,2,2)$ & @691 & 23.63 & 30.40 & 37.30 & 6.75 & 1.61 & 95.1 & 96.7 \\
a15 $(1.5,2,2)$ & @751 & 23.65 & 30.37 & 37.29 & 6.76 & 1.59 & 95.3 & 96.5 \\
argmax $(1,2,1.25)$ & @691 & 23.69 & 30.58 & 36.82 & 6.66 & 1.60 & 95.3 & 96.2 \\
argmax $(1,2,1.25)$ & @751 & 23.69 & 30.57 & 36.80 & 6.65 & 1.60 & 95.0 & 96.4 \\
pt3 $(1.25,3,3)$ & @691 & 23.68 & 30.47 & 37.08 & 6.71 & 1.61 & 95.5 & 97.4 \\
pt3 $(1.25,3,3)$ & @751 & 23.66 & 30.45 & 37.06 & 6.70 & 1.60 & 95.5 & 97.6 \\
pt4 $(1.25,5,5)$ & @691 & 23.65 & 30.37 & 36.97 & 6.72 & 1.59 & 95.5 & 96.9 \\
pt4 $(1.25,5,5)$ & @751 & 23.66 & 30.34 & 36.93 & 6.72 & 1.59 & 95.9 & 97.1 \\
\bottomrule
\end{tabular}
\caption{Extrapolation-vector ablation, full metric suite at both checkpoints (the argmax row is the validation run trained at the weight-space optima in Table~\ref{tab:frontier} $\lambda{=}(1,2,1.25)$).}
\label{tab:ofat-full}
\end{table*}
\begin{table*}[t]
\centering
\scriptsize
\begin{tabular}{lccccccc}
\toprule
$\lambda$ (aes,\,ocr,\,gen) & Pick & Clip & HPS & Aes & ImgRwd & OCR & Gen \\
\midrule
origin $(1,1,1)$ (DiffusionOPD) & 23.69 & 30.55 & 36.83 & 6.66 & 1.60 & 93.3 & 95.3 \\
\midrule
$(1,\,1.5,\,1.5)$ & 23.69 & 30.59 & 36.82 & 6.64 & 1.61 & 94.5 & 96.9 \\
$(1,\,1.5,\,2)$ & 23.71 & 30.61 & 36.81 & 6.64 & 1.60 & 94.0 & 97.1 \\
$(1,\,1.5,\,3)$ & 23.68 & 30.57 & 36.70 & 6.64 & 1.60 & 94.6 & 97.1 \\
$(1,\,1.5,\,5)$ & 23.64 & 30.47 & 36.53 & 6.66 & 1.59 & 94.0 & 96.9 \\
$(1,\,2,\,1.5)$ & 23.68 & 30.55 & 36.79 & 6.65 & 1.60 & 95.4 & 96.9 \\
$(1,\,2,\,2)$ & 23.67 & 30.59 & 36.74 & 6.64 & 1.60 & 94.7 & 97.2 \\
$(1,\,2,\,3)$ & 23.67 & 30.55 & 36.74 & 6.64 & 1.60 & 94.9 & 97.2 \\
$(1,\,2,\,5)$ & 23.66 & 30.50 & 36.59 & 6.66 & 1.60 & 94.9 & 97.0 \\
$(1,\,3,\,1.5)$ & 23.68 & 30.64 & 36.78 & 6.65 & 1.60 & 95.7 & 96.6 \\
$(1,\,3,\,2)$ & 23.67 & 30.59 & 36.77 & 6.65 & 1.60 & 96.4 & 97.1 \\
$(1,\,3,\,3)$ & 23.67 & 30.47 & 36.72 & 6.65 & 1.60 & 96.3 & 97.1 \\
$(1,\,3,\,5)$ & 23.64 & 30.51 & 36.54 & 6.65 & 1.59 & 96.3 & 97.3 \\
$(1,\,5,\,1.5)$ & 23.65 & 30.43 & 36.70 & 6.67 & 1.61 & 95.9 & 96.0 \\
$(1,\,5,\,2)$ & 23.66 & 30.48 & 36.65 & 6.66 & 1.60 & 96.5 & 96.9 \\
$(1,\,5,\,3)$ & 23.64 & 30.38 & 36.59 & 6.66 & 1.59 & 96.3 & 97.4 \\
$(1,\,5,\,5)$ & 23.63 & 30.40 & 36.44 & 6.66 & 1.58 & 96.2 & 96.8 \\
\midrule
$(1.25,\,1.5,\,1.5)$ & 23.68 & 30.51 & 37.14 & 6.72 & 1.60 & 94.4 & 96.6 \\
$(1.25,\,1.5,\,2)$ & 23.69 & 30.50 & 37.15 & 6.72 & 1.61 & 94.7 & 97.1 \\
$(1.25,\,1.5,\,3)$ & 23.67 & 30.49 & 37.08 & 6.72 & 1.60 & 94.4 & 97.3 \\
$(1.25,\,1.5,\,5)$ & 23.68 & 30.47 & 37.01 & 6.71 & 1.60 & 94.3 & 96.7 \\
$(1.25,\,2,\,1.5)$ & 23.68 & 30.44 & 37.10 & 6.72 & 1.61 & 94.6 & 97.0 \\
$(1.25,\,2,\,2)$ & 23.70 & 30.50 & 37.16 & 6.72 & 1.61 & 95.1 & 97.0 \\
$(1.25,\,2,\,3)$ & 23.69 & 30.45 & 37.09 & 6.71 & 1.60 & 95.3 & 97.1 \\
$(1.25,\,2,\,5)$ & 23.68 & 30.39 & 37.04 & 6.72 & 1.59 & 94.6 & 96.9 \\
$(1.25,\,3,\,1.5)$ & 23.66 & 30.54 & 37.10 & 6.70 & 1.60 & 95.8 & 96.5 \\
$(1.25,\,3,\,2)$ & 23.68 & 30.45 & 37.10 & 6.71 & 1.61 & 95.4 & 97.2 \\
$(1.25,\,3,\,3)$ & 23.66 & 30.45 & 37.06 & 6.70 & 1.60 & 95.5 & 97.6 \\
$(1.25,\,3,\,5)$ & 23.66 & 30.37 & 36.95 & 6.72 & 1.59 & 95.4 & 97.0 \\
$(1.25,\,5,\,1.5)$ & 23.66 & 30.38 & 37.06 & 6.72 & 1.59 & 95.8 & 96.3 \\
$(1.25,\,5,\,2)$ & 23.66 & 30.41 & 37.06 & 6.73 & 1.59 & 95.8 & 97.2 \\
$(1.25,\,5,\,3)$ & 23.69 & 30.38 & 37.01 & 6.71 & 1.59 & 96.2 & 97.3 \\
$(1.25,\,5,\,5)$ & 23.66 & 30.34 & 36.93 & 6.72 & 1.59 & 95.9 & 97.1 \\
\midrule
$(1.5,\,1.5,\,2)$ & 23.64 & 30.36 & 37.31 & 6.77 & 1.59 & 94.3 & 97.0 \\
$(1.5,\,1.5,\,3)$ & 23.64 & 30.32 & 37.26 & 6.76 & 1.59 & 94.2 & 96.9 \\
$(1.5,\,1.5,\,5)$ & 23.65 & 30.30 & 37.20 & 6.76 & 1.60 & 93.9 & 97.1 \\
$(1.5,\,2,\,1.5)$ & 23.63 & 30.33 & 37.27 & 6.76 & 1.60 & 95.5 & 96.3 \\
$(1.5,\,2,\,2)$ & 23.65 & 30.37 & 37.29 & 6.76 & 1.59 & 95.3 & 96.5 \\
$(1.5,\,2,\,3)$ & 23.64 & 30.35 & 37.29 & 6.75 & 1.59 & 95.2 & 97.4 \\
$(1.5,\,2,\,5)$ & 23.64 & 30.24 & 37.20 & 6.76 & 1.60 & 94.9 & 96.8 \\
$(1.5,\,3,\,1.5)$ & 23.64 & 30.31 & 37.28 & 6.77 & 1.60 & 95.7 & 96.4 \\
$(1.5,\,3,\,2)$ & 23.64 & 30.36 & 37.27 & 6.76 & 1.59 & 96.1 & 97.3 \\
$(1.5,\,3,\,3)$ & 23.63 & 30.42 & 37.21 & 6.76 & 1.60 & 95.4 & 97.1 \\
$(1.5,\,3,\,5)$ & 23.63 & 30.24 & 37.18 & 6.76 & 1.60 & 95.3 & 96.7 \\
$(1.5,\,5,\,1.5)$ & 23.64 & 30.34 & 37.24 & 6.77 & 1.59 & 95.7 & 96.2 \\
$(1.5,\,5,\,2)$ & 23.63 & 30.28 & 37.22 & 6.76 & 1.59 & 95.3 & 96.8 \\
$(1.5,\,5,\,3)$ & 23.64 & 30.26 & 37.21 & 6.77 & 1.60 & 95.1 & 97.2 \\
$(1.5,\,5,\,5)$ & 23.63 & 30.18 & 37.14 & 6.76 & 1.58 & 96.0 & 96.9 \\
\bottomrule
\end{tabular}
\caption{Full $\lambda$-grid response surface at checkpoint 751, all seven metrics. Blocks top to bottom: $\lambda_{\mathrm{aes}}{=}1,\,1.25,\,1.5$; within each, $\lambda_{\mathrm{ocr}},\lambda_{\mathrm{gen}}\in\{1.5,2,3,5\}$ in lexicographic order. Cell $(1.5,1.5,1.5)$ evaluated at checkpoint 691 only.}
\label{tab:grid-full-751}
\end{table*}
\begin{table*}[t]
\centering
\scriptsize
\begin{tabular}{lccccccc}
\toprule
$\lambda$ (aes,\,ocr,\,gen) & Pick & Clip & HPS & Aes & ImgRwd & OCR & Gen \\
\midrule
origin $(1,1,1)$ (DiffusionOPD) & 23.69 & 30.68 & 36.82 & 6.65 & 1.61 & 92.9 & 95.7 \\
\midrule
$(1,\,1.5,\,1.5)$ & 23.69 & 30.52 & 36.82 & 6.66 & 1.61 & 94.2 & 96.7 \\
$(1,\,1.5,\,2)$ & 23.69 & 30.59 & 36.78 & 6.65 & 1.60 & 94.3 & 96.9 \\
$(1,\,1.5,\,3)$ & 23.68 & 30.58 & 36.67 & 6.65 & 1.60 & 94.3 & 97.5 \\
$(1,\,1.5,\,5)$ & 23.65 & 30.44 & 36.55 & 6.66 & 1.60 & 94.4 & 96.9 \\
$(1,\,2,\,1.5)$ & 23.70 & 30.62 & 36.81 & 6.65 & 1.60 & 95.7 & 96.4 \\
$(1,\,2,\,2)$ & 23.68 & 30.57 & 36.79 & 6.65 & 1.61 & 95.6 & 97.3 \\
$(1,\,2,\,3)$ & 23.68 & 30.59 & 36.69 & 6.64 & 1.60 & 94.5 & 96.9 \\
$(1,\,2,\,5)$ & 23.65 & 30.48 & 36.60 & 6.65 & 1.59 & 95.2 & 97.0 \\
$(1,\,3,\,1.5)$ & 23.68 & 30.53 & 36.78 & 6.65 & 1.60 & 95.5 & 96.6 \\
$(1,\,3,\,2)$ & 23.68 & 30.59 & 36.79 & 6.65 & 1.61 & 96.4 & 97.0 \\
$(1,\,3,\,3)$ & 23.68 & 30.49 & 36.76 & 6.66 & 1.60 & 95.7 & 97.1 \\
$(1,\,3,\,5)$ & 23.65 & 30.46 & 36.52 & 6.65 & 1.58 & 95.7 & 96.8 \\
$(1,\,5,\,1.5)$ & 23.65 & 30.45 & 36.71 & 6.66 & 1.59 & 96.3 & 96.3 \\
$(1,\,5,\,2)$ & 23.65 & 30.39 & 36.67 & 6.66 & 1.59 & 96.2 & 96.6 \\
$(1,\,5,\,3)$ & 23.66 & 30.42 & 36.65 & 6.67 & 1.59 & 96.0 & 97.2 \\
$(1,\,5,\,5)$ & 23.63 & 30.26 & 36.50 & 6.67 & 1.59 & 95.8 & 96.8 \\
\midrule
$(1.25,\,1.5,\,1.5)$ & 23.68 & 30.51 & 37.18 & 6.72 & 1.60 & 94.9 & 96.1 \\
$(1.25,\,1.5,\,2)$ & 23.69 & 30.55 & 37.15 & 6.71 & 1.60 & 94.3 & 96.9 \\
$(1.25,\,1.5,\,3)$ & 23.70 & 30.50 & 37.08 & 6.71 & 1.60 & 93.2 & 97.5 \\
$(1.25,\,1.5,\,5)$ & 23.67 & 30.43 & 37.02 & 6.71 & 1.60 & 94.2 & 96.9 \\
$(1.25,\,2,\,1.5)$ & 23.68 & 30.50 & 37.12 & 6.71 & 1.60 & 95.3 & 96.4 \\
$(1.25,\,2,\,2)$ & 23.69 & 30.54 & 37.14 & 6.70 & 1.61 & 95.3 & 96.8 \\
$(1.25,\,2,\,3)$ & 23.70 & 30.52 & 37.11 & 6.71 & 1.60 & 95.2 & 97.1 \\
$(1.25,\,2,\,5)$ & 23.67 & 30.39 & 37.02 & 6.73 & 1.60 & 95.0 & 96.7 \\
$(1.25,\,3,\,1.5)$ & 23.69 & 30.46 & 37.16 & 6.72 & 1.61 & 95.2 & 96.7 \\
$(1.25,\,3,\,2)$ & 23.68 & 30.48 & 37.10 & 6.71 & 1.60 & 95.7 & 96.6 \\
$(1.25,\,3,\,3)$ & 23.68 & 30.47 & 37.08 & 6.71 & 1.61 & 95.5 & 97.4 \\
$(1.25,\,3,\,5)$ & 23.67 & 30.39 & 36.99 & 6.72 & 1.60 & 95.3 & 96.8 \\
$(1.25,\,5,\,1.5)$ & 23.64 & 30.36 & 37.05 & 6.72 & 1.60 & 96.0 & 95.8 \\
$(1.25,\,5,\,2)$ & 23.67 & 30.38 & 37.10 & 6.73 & 1.60 & 96.0 & 96.7 \\
$(1.25,\,5,\,3)$ & 23.66 & 30.36 & 37.04 & 6.71 & 1.60 & 96.2 & 97.7 \\
$(1.25,\,5,\,5)$ & 23.65 & 30.37 & 36.97 & 6.72 & 1.59 & 95.5 & 96.9 \\
\midrule
$(1.5,\,1.5,\,1.5)$ & 23.62 & 30.38 & 37.29 & 6.76 & 1.60 & 94.2 & 96.4 \\
$(1.5,\,1.5,\,2)$ & 23.62 & 30.41 & 37.30 & 6.75 & 1.60 & 94.6 & 97.3 \\
$(1.5,\,1.5,\,3)$ & 23.64 & 30.36 & 37.28 & 6.76 & 1.60 & 94.6 & 96.9 \\
$(1.5,\,1.5,\,5)$ & 23.63 & 30.32 & 37.21 & 6.75 & 1.60 & 94.5 & 97.1 \\
$(1.5,\,2,\,1.5)$ & 23.62 & 30.35 & 37.28 & 6.77 & 1.60 & 95.1 & 96.6 \\
$(1.5,\,2,\,2)$ & 23.63 & 30.40 & 37.30 & 6.75 & 1.61 & 95.1 & 96.7 \\
$(1.5,\,2,\,3)$ & 23.63 & 30.33 & 37.29 & 6.76 & 1.60 & 95.0 & 97.4 \\
$(1.5,\,2,\,5)$ & 23.63 & 30.26 & 37.24 & 6.78 & 1.59 & 95.0 & 96.9 \\
$(1.5,\,3,\,1.5)$ & 23.62 & 30.39 & 37.28 & 6.76 & 1.60 & 95.4 & 96.2 \\
$(1.5,\,3,\,2)$ & 23.64 & 30.37 & 37.28 & 6.76 & 1.60 & 95.3 & 97.1 \\
$(1.5,\,3,\,3)$ & 23.64 & 30.39 & 37.26 & 6.75 & 1.59 & 95.7 & 97.4 \\
$(1.5,\,3,\,5)$ & 23.62 & 30.26 & 37.14 & 6.76 & 1.60 & 94.9 & 96.9 \\
$(1.5,\,5,\,1.5)$ & 23.62 & 30.29 & 37.25 & 6.76 & 1.60 & 95.7 & 95.5 \\
$(1.5,\,5,\,2)$ & 23.62 & 30.29 & 37.22 & 6.76 & 1.59 & 96.0 & 96.5 \\
$(1.5,\,5,\,3)$ & 23.64 & 30.31 & 37.24 & 6.75 & 1.60 & 95.5 & 97.6 \\
$(1.5,\,5,\,5)$ & 23.63 & 30.20 & 37.21 & 6.77 & 1.59 & 95.9 & 96.7 \\
\bottomrule
\end{tabular}
\caption{Full $\lambda$-grid response surface at checkpoint 691, all seven metrics. Blocks top to bottom: $\lambda_{\mathrm{aes}}{=}1,\,1.25,\,1.5$; within each, $\lambda_{\mathrm{ocr}},\lambda_{\mathrm{gen}}\in\{1.5,2,3,5\}$ in lexicographic order. Cell $(1.5,1.5,1.5)$ evaluated at checkpoint 691 only.}
\label{tab:grid-full-691}
\end{table*}

\end{document}